\documentclass[11pt]{article}
\usepackage[a4paper,margin=0.92in]{geometry}
\usepackage{iftex}
\ifPDFTeX\pdfoutput=1\usepackage[utf8]{inputenc}\fi
\usepackage[T1]{fontenc}
\usepackage{microtype}
\usepackage{times}
\usepackage{amsmath,amssymb,amsthm,mathtools}
\usepackage{booktabs}
\usepackage{multirow}
\usepackage{array}
\usepackage{tabularx}
\usepackage{graphicx}
\usepackage{xcolor}
\usepackage{tikz}
\usepackage{pgfplots}
\pgfplotsset{compat=1.18}
\usetikzlibrary{arrows.meta,positioning,shapes.geometric}
\usepackage{placeins}
\usepackage{enumitem}
\usepackage[numbers,sort&compress]{natbib}

\definecolor{secblue}{HTML}{0B5394}
\definecolor{linkblue}{HTML}{1A5FB4}
\definecolor{absbg}{HTML}{F3F5F8}

\usepackage[
  colorlinks=true,
  linkcolor=linkblue,
  citecolor=teal!70!black,
  urlcolor=linkblue,
  pdfauthor={Qifei Wu},
  pdftitle={Trans-KV: Geometry-Decoupled Dual-Regime Streaming Quantization for Heterogeneous Long-Context KV Caches},
  pdfsubject={Zero-Calibration Mixed-Precision KV-Cache Quantization Across Dense and Sparse MoE Transformers}
]{hyperref}

\makeatletter
\renewcommand\section{\@startsection {section}{1}{\z@}%
  {-13pt \@plus -2pt \@minus -2pt}%
  {5.5pt \@plus 1pt}%
  {\large\bfseries\sffamily\color{secblue}}}
\renewcommand\subsection{\@startsection{subsection}{2}{\z@}%
  {-9.5pt \@plus -2pt \@minus -1pt}%
  {3.8pt \@plus 1pt}%
  {\normalsize\bfseries\sffamily\color{secblue!90!black}}}
\renewcommand\subsubsection{\@startsection{subsubsection}{3}{\z@}%
  {-7.5pt \@plus -1pt \@minus -1pt}%
  {2.8pt \@plus 1pt}%
  {\normalsize\bfseries\color{black!88}}}
\makeatother

\newcommand{\R}{\mathbb{R}}
\newcommand{\E}{\mathbb{E}}

\newcommand{\Cov}{\operatorname{Cov}}

\newcommand{\softmax}{\operatorname{softmax}}

\newcommand{\calL}{\mathcal{L}}
\newcommand{\bx}{\mathbf{x}}
\newcommand{\bq}{\mathbf{q}}
\newcommand{\bk}{\mathbf{k}}
\newcommand{\bv}{\mathbf{v}}
\newcommand{\bo}{\mathbf{o}}
\newcommand{\ba}{\mathbf{a}}
\newcommand{\bz}{\mathbf{z}}
\newcommand{\bK}{\mathbf{K}}
\newcommand{\bV}{\mathbf{V}}
\newcommand{\bQ}{\mathbf{Q}}
\newcommand{\bW}{\mathbf{W}}
\newcommand{\bR}{\mathbf{R}}
\newcommand{\bSigma}{\boldsymbol{\Sigma}}
\newcommand{\method}{\textsc{Trans-KV}}
\newcommand{\ckv}{c_{\mathrm{kv}}}
\newcommand{\kvunit}{B/tok/head}

\theoremstyle{plain}
\newtheorem{theorem}{Theorem}[section]
\newtheorem{proposition}[theorem]{Proposition}
\newcounter{alg}

\begin{document}
\thispagestyle{plain}

\begin{center}
  \vspace*{-0.48cm}
  {\LARGE\bfseries \method: Geometry-Decoupled Dual-Regime Streaming\\[4pt]
  Quantization for Heterogeneous Long-Context KV Caches}\\[10pt]
  {\large\bfseries Qifei Wu}\\[4pt]
  {\footnotesize\color{black!72}Independent Researcher \hspace{1.0em} Email: \href{mailto:hawk.wu4@gmail.com}{\texttt{hawk.wu4@gmail.com}} \hspace{1.0em} \mbox{Code: \href{https://github.com/cluster1900/trans-kv}{\texttt{github.com/cluster1900/trans-kv}}}}
\end{center}

\vspace{4pt}
{\setlength{\fboxsep}{10.5pt}%
\noindent\colorbox{absbg}{%
  \parbox{\dimexpr\linewidth-21pt\relax}{%
    \small\linespread{1.15}\selectfont\color{black!92}%
    \noindent\hangindent=5.4em\hangafter=1%
    {\sffamily\bfseries\color{black}\makebox[4.5em][l]{Abstract}}\hspace{0.9em}%
    A model that compresses a document's key--value (KV) cache before users ask questions must preserve passages whose relevance is still unknown. In a fixed-width comparison on Gemma-4, rotating keys and values raises attention error on a dense model with separate projections and lowers it on a sparse mixture-of-experts (MoE) model with shared projections. We introduce \method, a streaming quantizer that retains every global cache position. Blockwise key--value alignment selects the candidate representations, and observed prefix queries guide bit allocation across key channels and value positions without external calibration. At a nominal $384$ bytes per token per KV head, \method\ reduces geometric-mean full-context attention-output normalized mean-squared error (NMSE) by $64.8\%$ on the dense model and $81.2\%$ on the sparse model relative to a two-bit KIVI-style baseline. For inputs up to $16{,}384$ tokens, the $448$-byte configuration meets a prespecified $0.02$ non-inferiority margin against bfloat16 (BF16) on scores pooled across six task groups, using the mean paired difference on the dense model and the $10\%$ trimmed mean on the sparse model. At $128\text{K}$ tokens, the two configurations use $19.6\%$--$27.6\%$ of BF16 logical KV storage; the unfused decoder is slower than BF16 on single requests.\par\vspace{4.5pt}%
    \noindent\hangindent=5.4em\hangafter=1%
    {\sffamily\bfseries\color{black}\makebox[4.5em][l]{Keywords}}\hspace{0.9em}%
    KV-Cache Quantization, Key--Value Collinearity, Temporal Axis Asymmetry, Rate--Distortion Allocation, Mixture-of-Experts, Walsh--Hadamard Transform, Finite-Sample Inference\par
  }%
}}
\vspace{3pt}

\section{Introduction}
\label{sec:intro}

A document question-answering system can reuse a single key--value (KV) cache across multiple questions. Once the document is encoded, each query reads earlier keys to locate relevant positions and combines their values to form the attention output. As the document grows, the memory required by global attention layers grows linearly with context length~\citep{liu2024kivi}. Compressing this history during prefill lowers the memory footprint for every subsequent question, yet requires committing to a compressed representation before knowing which passage a user will ask about.

Existing methods address this problem at different levels. SnapKV retains positions selected from attention near the end of a prompt~\citep{li2024snapkv}, whereas RefreshKV revisits the full input during generation to update that working set~\citep{xu2025refreshkv}. Quantization retains every position instead: KIVI groups keys by channel and values by token at fixed bit widths~\citep{liu2024kivi}, and RotateKV applies outlier-aware rotations to reduce low-bit quantization error~\citep{su2025rotatekv}. When a cache must remain compressed across future questions, basis selection and bit allocation interact. Rotating a block alters which key channels can be quantized coarsely, while prefix attention provides only partial information about which value positions later queries will retrieve.

We study this interaction on two Gemma-4 models~\citep{gemma2026gemma4}: the dense E4B model, whose global layers use separate key and value projections, and the sparse mixture-of-experts (MoE) model 26B-A4B, whose global layers share them. Holding bit widths fixed at two-bit keys and three-bit values with identical group sizes, applying a shared Walsh--Hadamard rotation raises attention-output error by $8.1\%$ on E4B and reduces it to $1/2.21$ of its unrotated level on 26B-A4B (Figure~\ref{fig:pareto}). A second empirical pattern governs bit allocation: across $936$ dense-model blocks, prefix and held-out queries yield closely correlated estimates of log energy across key channels (median Pearson correlation $0.82$), whereas attention weights across value positions shift substantially on some blocks, including five with negative rank correlation.

\method\ uses both observations to quantize one historical block at a time. It measures per-channel key--value collinearity---capturing blockwise key--value alignment---to select between raw and rotated candidate representations. On low-alignment blocks, weakly queried key channels can be quantized to one bit so that saved bits upgrade higher-sensitivity channels; for values, prefix-derived importance weights are shrunk toward the block mean. Each candidate is scored on observed prefix queries and orthogonal probes, and the representation with the lowest reconstructed attention-output error within the byte ceiling is retained. The procedure keeps all global positions and requires no external calibration corpus.

\begin{figure}[t]
\centering
\begin{tikzpicture}
\definecolor{cAXQ}{HTML}{0072B2}
\definecolor{cUnif}{HTML}{D55E00}
\definecolor{cV3}{HTML}{009E73}
\definecolor{cRot}{HTML}{CC79A7}
\definecolor{cAttn}{HTML}{E69F00}
\node[draw=gray!45, fill=gray!4, rounded corners=2pt, inner xsep=8pt, inner ysep=3.5pt, font=\scriptsize] {
    \begin{tabular}{@{}lll@{}}
    \tikz[baseline=-0.5ex]\draw[cAXQ, line width=1.4pt] (0,0) -- (0.42,0) node[midway, circle, fill=cAXQ, inner sep=1.3pt]{};~\textbf{Trans-KV (Ours)} &
    \tikz[baseline=-0.5ex]\draw[cUnif, dashed, line width=1.1pt] (0,0) -- (0.42,0) node[midway, rectangle, fill=cUnif, inner sep=1.4pt]{};~Uniform Reference (KIVI-2/3) &
    \tikz[baseline=-0.5ex]\fill[cUnif] (0,0.06) -- (-0.07,-0.06) -- (0.07,-0.06) -- cycle;~Uniform K2V3 ($g{=}64$) \\[2pt]
    \tikz[baseline=-0.5ex]\fill[cRot] (0,0.08) -- (-0.07,0) -- (0,-0.08) -- (0.07,0) -- cycle;~Hadamard K2V3 (Uncond.\ Rotation) &
    \tikz[baseline=-0.5ex]\draw[cV3, dotted, line width=1.2pt] (0,0) -- (0.42,0) node[midway, circle, fill=cV3, inner sep=1.2pt]{};~Token-Mixed 4/2-bit &
    \tikz[baseline=-0.5ex]\draw[cAttn, line width=1.1pt] (-0.06,-0.06) -- (0.06,0.06) (-0.06,0.06) -- (0.06,-0.06);~AttnSum-Mixed
    \end{tabular}
};
\end{tikzpicture}

\vspace{4pt}
\begin{minipage}[b]{0.485\linewidth}
\centering
\resizebox{\linewidth}{!}{%
\begin{tikzpicture}
\definecolor{cAXQ}{HTML}{0072B2}
\definecolor{cUnif}{HTML}{D55E00}
\definecolor{cV3}{HTML}{009E73}
\definecolor{cRot}{HTML}{CC79A7}
\definecolor{cAttn}{HTML}{E69F00}
\begin{axis}[
    width=7.4cm,
    height=5.0cm,
    xlabel={Nominal KV Budget (B/tok/head)},
    ylabel={Attention Output NMSE $\downarrow$ (log)},
    ymode=log,
    xmin=302, xmax=562,
    ymin=0.0003, ymax=0.026,
    xtick={320,384,448,480,544},
    grid=both,
    major grid style={gray!20},
    minor grid style={gray!8},
    tick label style={font=\scriptsize},
    label style={font=\footnotesize},
]
\addplot[color=cAXQ, mark=*, mark size=2.1pt, line width=1.4pt] coordinates {
    (320, 0.012177) (384, 0.003682) (448, 0.001341) (480, 0.000935)
};
\addplot[color=cUnif, mark=square*, mark size=1.9pt, dashed, line width=1.1pt] coordinates {
    (320, 0.014505) (384, 0.010459) (448, 0.002109) (480, 0.001727)
};
\addplot[color=cUnif, mark=triangle*, mark size=2.3pt, only marks] coordinates {(384, 0.006093)};
\addplot[color=cRot, mark=diamond*, mark size=2.5pt, only marks] coordinates {(384, 0.006589)};
\addplot[color=cV3, mark=*, mark size=1.8pt, dotted, line width=1.2pt] coordinates {(448, 0.003281) (480, 0.002242)};
\addplot[color=cAttn, mark=x, mark size=2.5pt, line width=1.1pt, only marks] coordinates {(480, 0.002429) (544, 0.002135)};

\node[font=\scriptsize, text=cAXQ!95!black, fill=white, draw=cAXQ!55, rounded corners=1.5pt, inner sep=2.2pt, anchor=south west] (gainA) at (axis cs:308,0.00044) {\textbf{2.84$\times$} lower vs.\ KIVI-2};
\draw[->, >=stealth, cAXQ!85!black, line width=0.8pt] (gainA.north east) -- (axis cs:381,0.00345);

\node[font=\scriptsize, text=cRot!85!black, fill=white, draw=cRot!50, rounded corners=1.5pt, inner sep=2.2pt, anchor=north east] (rotA) at (axis cs:555,0.0215) {At $384$: Rot.\ hurts K2V3 ($+8.1\%$)};
\end{axis}
\end{tikzpicture}%
}

\vspace{1pt}
{\footnotesize \textbf{(a) Dense Untied-KV Regime} ($c_{\mathrm{kv}} < 0.50$, $N{=}144$)}
\end{minipage}\hfill
\begin{minipage}[b]{0.485\linewidth}
\centering
\resizebox{\linewidth}{!}{%
\begin{tikzpicture}
\definecolor{cAXQ}{HTML}{0072B2}
\definecolor{cUnif}{HTML}{D55E00}
\definecolor{cV3}{HTML}{009E73}
\definecolor{cRot}{HTML}{CC79A7}
\definecolor{cAttn}{HTML}{E69F00}
\begin{axis}[
    width=7.4cm,
    height=5.0cm,
    xlabel={Nominal KV Budget (B/tok/head)},
    ylabel={Attention Output NMSE $\downarrow$ (log)},
    ymode=log,
    xmin=302, xmax=562,
    ymin=0.0003, ymax=0.026,
    xtick={320,384,448,480,544},
    grid=both,
    major grid style={gray!20},
    minor grid style={gray!8},
    tick label style={font=\scriptsize},
    label style={font=\footnotesize},
]
\addplot[color=cAXQ, mark=*, mark size=2.1pt, line width=1.4pt] coordinates {
    (320, 0.006898) (384, 0.001666) (448, 0.000678) (480, 0.000443)
};
\addplot[color=cUnif, mark=square*, mark size=1.9pt, dashed, line width=1.1pt] coordinates {
    (320, 0.014960) (384, 0.008880) (448, 0.001689) (480, 0.001277)
};
\addplot[color=cUnif, mark=triangle*, mark size=2.3pt, only marks] coordinates {(384, 0.007133)};
\addplot[color=cRot, mark=diamond*, mark size=2.5pt, only marks] coordinates {(384, 0.003224)};
\addplot[color=cV3, mark=*, mark size=1.8pt, dotted, line width=1.2pt] coordinates {(448, 0.003034) (480, 0.002012)};
\addplot[color=cAttn, mark=x, mark size=2.5pt, line width=1.1pt, only marks] coordinates {(480, 0.002469) (544, 0.002079)};

\node[font=\scriptsize, text=cAXQ!95!black, fill=white, draw=cAXQ!55, rounded corners=1.5pt, inner sep=2.2pt, anchor=south west] (gainB) at (axis cs:308,0.00040) {\textbf{5.33$\times$} lower vs.\ KIVI-2};
\draw[->, >=stealth, cAXQ!85!black, line width=0.8pt] (gainB.north east) -- (axis cs:381,0.00156);

\node[font=\scriptsize, text=cRot!85!black, fill=white, draw=cRot!50, rounded corners=1.5pt, inner sep=2.2pt, anchor=north east] (rotB) at (axis cs:555,0.0215) {At $384$: Rot.\ cuts K2V3 ($2.21\times$)};
\end{axis}
\end{tikzpicture}%
}

\vspace{1pt}
{\footnotesize \textbf{(b) Sparse MoE Tied-KV Regime} ($c_{\mathrm{kv}} \ge 0.50$, $N{=}144$)}
\end{minipage}
\vspace{3pt}
\caption{\textbf{The same rotation changes attention error in opposite directions on the two models.} Each point is the geometric mean of full-context attention-output NMSE over $144$ held-out contexts per model. We quantize one $256$-token block and score $128$ unseen query positions per consumer layer. At $384$ bytes per token per KV head, rotating the uniform two-bit keys and three-bit values raises error by $8.1\%$ on the dense model and lowers it to $1/2.21$ of its original value on MoE. \textsc{Trans-KV} has lower error than either fixed-width control on both models.}
\label{fig:pareto}
\end{figure}

Our main empirical findings are as follows:
\begin{itemize}[leftmargin=*,itemsep=2pt,topsep=2pt]
    \item The fixed-width rotation control motivates choosing the quantization basis per block. In a $30$-layer MoE replay at a nominal $384$ bytes per token per KV head, \method\ reduces active-layer router-weight $L_1$ drift by $30.4\%$ relative to KIVI-2 across $86$ development contexts.
    \item Across $144$ held-out contexts per model at the $384$-byte budget, KIVI-2 incurs $2.84\times$ and $5.33\times$ the geometric-mean attention-output NMSE of \method\ on E4B and 26B-A4B, respectively. At $448$ bytes, prespecified tests confirm task-score non-inferiority to BF16 across $960$ dense-model and $840$ MoE contexts up to $16{,}384$ tokens, using the raw mean and pooled $10\%$ trimmed mean of paired differences.
    \item Single-GPU benchmarks at $128\text{K}$ tokens measure a $3.62\times$--$5.10\times$ reduction in logical KV storage relative to BF16 across the $384$- and $448$-byte configurations, alongside measured per-token decode latency.
\end{itemize}

\FloatBarrier
\section{Related Work}
\label{sec:related}

\paragraph{Selecting history for future queries.}
StreamingLLM, H2O, and SnapKV restrict which historical positions a query can attend to~\citep{xiao2024streamingllm,zhang2023h2o,li2024snapkv}. KVzip and KVzap score the prompt for reuse across questions, while Attention Matching represents a set of positions with a smaller weighted set~\citep{kim2025kvzip,jegou2026kvzap,zweiger2026attentionmatching}. RefreshKV updates its working set during generation by revisiting the full input~\citep{xu2025refreshkv}, and PiKV studies cache management in MoE inference~\citep{liu2025pikv}. Because our setting keeps a single compressed prefix available for subsequent questions without re-reading the prompt, Section~\ref{subsec:res_ablation_moe} compares slot selection and quantization at matched GPU cache budgets.

\paragraph{Choosing the quantization basis.}
KIVI quantizes keys per channel and values per token~\citep{liu2024kivi}. KVQuant, Coupled Quantization, and NOVA-KV adapt the quantization grid, codebook, or transform to activation statistics~\citep{hooper2024kvquant,zhang2024coupled,fernandez2026novakv}. QuaRot and SpinQuant apply orthogonal transforms to disperse outliers, and RotateKV combines channel reordering with grouped adaptive rotations~\citep{ashkboos2024quarot,liu2025spinquant,su2025rotatekv}. PolarQuant uses polar coordinates, QJL uses a sign sketch for inner products, and the inner-product variant of TurboQuant sketches the residual after vector quantization~\citep{han2025polarquant,zandieh2024qjl,zandieh2025turboquant}. Our rotation control changes only the coordinate basis of a uniform two-bit-key, three-bit-value quantizer while holding group size and byte budget fixed (Figure~\ref{fig:pareto}).

\paragraph{Choosing where to spend bits.}
MiKV and ZipCache allocate precision by token importance~\citep{yang2024mikv,he2024zipcache}, while GEAR stores sparse and low-rank corrections to quantization residuals~\citep{kang2024gear}. KVTuner searches for key and value precisions by layer, and RateQuant uses calibrated rate--distortion curves to allocate precision across heads~\citep{li2025kvtuner,zuo2026ratequant}. Within each global KV head, \method\ adjusts the precision of $512$ key channels and $256$ value positions per block online; Table~\ref{tab:competitor_matrix} summarizes the controls that isolate each design choice. On the MoE model, we track routing-weight drift alongside expert-set flips to separate these two downstream effects of quantization~\citep{gu2026routeflips}.

\begin{table}[!ht]
\centering
\caption{\textbf{Controls for attention reconstruction.} Each control runs in the same evaluation harness. Budgets are nominal bytes per token per KV head.}
\label{tab:competitor_matrix}
\small
\begin{tabularx}{\linewidth}{@{}l l >{\raggedright\arraybackslash}X@{}}
\toprule
Control & Budget & Design choice examined \\
\midrule
KIVI-2 & 384 & Fixed two-bit keys and values, with groups of 32. \\
Uniform / Hadamard K2V3 & 384 & Same bit widths and group size of 64, with or without a fixed rotation. \\
Token-Mixed 4/2-bit & 448, 480 & A trained scorer allocates precision by token. \\
AttnSum-Mixed & 480, 544 & Cumulative attention selects high-precision tokens. \\
\bottomrule
\end{tabularx}
\end{table}

\FloatBarrier
\section{Problem Formulation and Geometric Analysis}
\label{sec:problem}

Three properties guide the quantizer design. Moment matching bounds the support needed to represent a block in low dimension (Section~\ref{subsec:slot_theory}). A first-order analysis identifies how key and value errors affect the attention output (Section~\ref{subsec:perturbation}). Router margins give a sufficient condition for preserving expert selection in the MoE model (Section~\ref{subsec:collinearity_moe}).

\subsection{Streaming Cache Formulation and Global Slot-Retention Bound}
\label{subsec:slot_theory}

Scalars are italic ($N,d,T$), column vectors bold lowercase ($\bq,\bk,\bv,\ba$), and matrices bold uppercase ($\bK,\bV,\bQ,\bW,\bR$). Consider an autoregressive Transformer of context length $T$ that interleaves local sliding-window layers and global full-attention layers. Local layers have window length $W_{\mathrm{loc}}$ and head dimension $d_{\mathrm{loc}}$; because their $O(W_{\mathrm{loc}}d_{\mathrm{loc}})$ byte footprint is independent of $T$ ($<1\%$ of the Dense and $7.3\%$ of the MoE logical KV cache at $128\text{K}$), they remain in exact BF16. Each global KV-owning layer---shared by one or more consumer layers under cross-layer KV sharing (Appendix Table~\ref{tab:app_controls})---retains $S_{\mathrm{sink}}=32$ initial attention sinks and a warm first-in, first-out (FIFO) queue $(\bK_{\mathrm{warm}},\bV_{\mathrm{warm}})$ holding at least $W_{\mathrm{rec}}=96$ recent tokens in BF16, while quantizing older global history in contiguous blocks $\bK,\bV\in\R^{N\times d}$ ($N=256, d=512$; row $t$: $(\bk_t^\top,\bv_t^\top)$, Key channel $j$: $\bK_{:,j}$).

For global history $H$, unseen future query $Q$, target $Y$, and pre-query compressed state $M=C(H)$, log-loss excess Bayes risk obeys the conditional Information Bottleneck identity~\citep{tishby2000ib}:
\begin{equation}
    R^*(M) - R^*(H) = I(Y; H \mid M, Q). \label{eq:ib}
\end{equation}
The excess is positive whenever histories sharing the same compressed state and query induce different answer distributions with positive probability. Tchakaloff's quadrature theorem~\citep{bayer2006tchakaloff} gives a constructive upper bound on the support size needed for exact moment matching (proof in Appendix~\ref{app:proofs}):

\begin{theorem}[Positive-Mass Joint-Moment Quadrature Bound]
\label{thm:tchakaloff}
Let an $N$-token block with positive masses $m_i>0$ ($M_0=\sum_{i=1}^N m_i$) have partition function $Z(\bq)=\sum_{i=1}^N m_i e^{s(\bq,\bk_i)}$, output $\bo(\bq)=Z(\bq)^{-1}\sum_{i=1}^N m_i e^{s(\bq,\bk_i)}\bv_i$, effective Key dimension $r$ ($s(\bq,\bk_i)=b(\bq)+t(\bq)^\top\bx_i$, $\bx_i\in\R^r$, $|t(\bq)^\top\bx_i|\le\delta$), and effective Value dimension $a$ ($\bv_i=\bv_0+\mathbf{U}\mathbf{y}_i$, $\mathbf{y}_i\in\R^a$, $\|\bv_i-\bv_0\|_2\le R$). Then there exists a quadrature estimator $(\widehat{Z},\widehat{\bo})$ supported on at most $D=\min\{N,(a+1)\binom{r+p}{p}\}$ positive-mass slots chosen from $\{(\bk_i,\bv_i)\}_{i=1}^N$ that integrates every polynomial of degree at most $p$ in $\bx$ and its products with each coordinate of $\mathbf{y}$ exactly. Its partition function and output satisfy $|\log\widehat{Z}(\bq)-\allowbreak\log Z(\bq)|\le\log(1+\rho_p)$ and $\|\widehat{\bo}(\bq)-\allowbreak\bo(\bq)\|_2\le\min(2R,2R\rho_p)$ with $\rho_p=2e^{2\delta}\delta^{p+1}/(p+1)!$, without depth-dependent error growth across recursive merge trees.
\end{theorem}

For $r=a=1$ and $p=2$, six slots suffice. When $N=256$ and the effective dimensions reach the ambient dimensions $r=a=512$, $(a+1)\binom{r+p}{p} > N$ for any $p\ge 1$, so the support bound reduces to $D=N$. Thus the theorem guarantees compression on low-dimensional blocks while leaving the full block size in ambient dimension; Section~\ref{subsec:res_ablation_moe} evaluates the empirical effect of slot removal on retrieval.

\subsection{Softmax Perturbation and Cross-Query Temporal Axis Asymmetry}
\label{subsec:perturbation}

For a scaled query $\bq\in\R^d$ with block logits $z_t=\bq^\top\bk_t$, weights $\ba=\softmax(\bz)$, and block output $\bo=\sum_{t=1}^N a_t\bv_t$, first-order Taylor expansion under quantization residuals $(\delta\bK,\delta\bV)$ gives:
\begin{equation}
    \delta \bo^{(1)} = \sum_{t=1}^{N} a_t\,\delta \bv_t + \sum_{t=1}^{N} a_t (\bv_t - \bo)\,\bq^\top \delta \bk_t. \label{eq:first_order}
\end{equation}
With unperturbed external context partition function $Z_{\mathrm{ctx}}(\bq)$, output $\bo_{\mathrm{ctx}}(\bq)$, block partition $Z_{\mathrm{blk}}(\bq)=\sum_{t=1}^N e^{z_t}$, and block mass $\alpha_{\mathrm{blk}}(\bq)=Z_{\mathrm{blk}}(\bq)/[Z_{\mathrm{ctx}}(\bq)+Z_{\mathrm{blk}}(\bq)]$, differentiating $\bo_{\mathrm{full}}=(1-\alpha_{\mathrm{blk}})\bo_{\mathrm{ctx}}+\alpha_{\mathrm{blk}}\bo$ bridges block-local and full-context perturbations:
\begin{equation}
    \delta\bo_{\mathrm{full}}^{(1)} = \alpha_{\mathrm{blk}}(\bq)\,\delta\bo^{(1)} + \alpha_{\mathrm{blk}}(\bq)\bigl(1-\alpha_{\mathrm{blk}}(\bq)\bigr)\bigl(\bo-\bo_{\mathrm{ctx}}(\bq)\bigr)\sum_{t=1}^{N} a_t\,\bq^\top\delta\bk_t. \label{eq:full_vs_block}
\end{equation}
Both intra-block error $\delta\bo^{(1)}$ and inter-block log-partition shift $\delta\log Z_{\mathrm{blk}}^{(1)}=\sum_{t=1}^N a_t\bq^\top\delta\bk_t$ couple to $\delta k_{t,j}$ through $q_j\,\delta k_{t,j}$, so $\E_{\bq}[q_j^2]$ governs full-context key sensitivity without requiring $Z_{\mathrm{ctx}}(\bq)$ at eviction time. Under zero-mean uncorrelated residuals ($\bSigma_{K,t}=\Cov(\delta\bk_t)$, $\bSigma_{V,t}=\Cov(\delta\bv_t)$, $h_t=a_t^2\|\bv_t-\bo\|_2^2$):
\begin{equation}
    \E_{\bq,\delta\bK,\delta\bV}\!\left[\|\delta \bo^{(1)}\|_2^2\right]
    = \sum_{t=1}^{N} \E_{\bq}[a_t^2]\operatorname{tr}(\bSigma_{V,t})
    + \sum_{t=1}^{N} \E_{\bq}\!\left[h_t\,\bq^\top \bSigma_{K,t}\bq\right]. \label{eq:second_order_exact}
\end{equation}
Although $\gamma_{tj}=\E_{\bq}[h_t q_j^2]$ and $\E_{\bq}[q_j^2]\E_{\bq}[h_t]$ differ by a median relative $L_1$ gap of $0.2687$ across $936$ blocks, marginal $(\E_{\bq}[q_j^2],\E_{\bq}[a_t^2])$ weighting matches full $\gamma_{tj}$ weighting within $0.7\%$ in whole-attention normalized mean-squared error (NMSE; Appendix Table~\ref{tab:app_ablation}). Here, $\E_{\bq}[q_j^2]$ reflects fixed head projections and Proportional Rotary Position Embedding (\texttt{p-RoPE}) frequencies and therefore persists across unseen queries, whereas $\pi_t=\E_{\bq}[a_t^2]$ shifts with future entity focus and can invert in rank. Under $g$-element min--max quantization $(\mathrm{lo},\mathrm{scale})$ with range $\Delta=\mathrm{hi}-\mathrm{lo}$ and $\mathrm{scale}=\Delta/(2^b-1)$---where group extrema incur zero error and the interior factor $\frac{g-2}{g}=\frac{62}{64}$ cancels across $\mathrm{Unif}[\mathrm{lo},\mathrm{hi}]$ MSE $\frac{g-2}{g}\frac{\Delta^2}{12(2^b-1)^2}$---the ratio of marginal MSE reductions from $1{\to}2$ bits versus $3{\to}4$ bits is:
\begin{equation}
    \frac{\left(2^1 - 1\right)^{-2} - \left(2^2 - 1\right)^{-2}}{\left(2^3 - 1\right)^{-2} - \left(2^4 - 1\right)^{-2}}
    = \frac{1 - \frac{1}{9}}{\frac{1}{49} - \frac{1}{225}}
    = \frac{8/9}{176/11025}
    = \frac{1225}{22} \approx 55.68, \label{eq:marginal_557}
\end{equation}
showing why quantizing persistently low-energy untied Key channels to $1$ bit frees substantial bit budget while Value tokens benefit from mean shrinkage and a $2$-bit floor.

\subsection{Projection Collinearity and Sparse MoE Router Margin Sensitivity}
\label{subsec:collinearity_moe}

For an orthogonal signed Walsh--Hadamard matrix $\bR_0\in\R^{d\times d}$ ($\bR_0\bR_0^\top=\mathbf{I}_d$), rotating $(\bK\bR_0,\allowbreak\bV\bR_0,\allowbreak\bQ\bR_0)$ preserves exact inner products. In tied global projections ($\bW_K=\bW_V$), $\bK$ and $\bV$ share aligned high-kurtosis channel spikes whose quantization residuals propagate into downstream sparse MoE routers:

\begin{proposition}[Sparse MoE Router Top-$k$ Invariance and Renormalized Weight $L_1$ Bound]
\label{prop:moe_router}
Across $M_E$ experts, let $\tilde{\mathbf{h}}(\mathbf{h})=d_{\mathrm{model}}^{-1/2}\boldsymbol{\gamma}_{\mathrm{router}}\odot\mathrm{RMSNorm}(\mathbf{h})$ denote the pre-normalized router input, $\mathbf{r}=\bW_{\mathrm{gate}}\tilde{\mathbf{h}}\in\R^{M_E}$ the full-precision logits sorted as $r_{(1)}\ge\dots\ge r_{(k)}\ge r_{(k+1)}\ge\dots\ge r_{(M_E)}$ with Top-$k$ set $S_k$ and boundary margin $\mathrm{gap}_k = r_{(k)} - r_{(k+1)} \ge 0$, and $\Delta\mathbf{r}=\bW_{\mathrm{gate}}\delta\tilde{\mathbf{h}}$ the perturbation under KV quantization. With max row $\ell_2$ norm $\|\cdot\|_{2,\infty}$ and max absolute row-sum norm $\|\cdot\|_\infty$, H\"older and Cauchy--Schwarz duality give
\begin{equation}
    \|\Delta\mathbf{r}\|_\infty \;\le\; \min\!\Big(\|\bW_{\mathrm{gate}}\|_{2,\infty}\|\delta\tilde{\mathbf{h}}\|_2,\; \|\bW_{\mathrm{gate}}\|_\infty\|\delta\tilde{\mathbf{h}}\|_\infty\Big). \label{eq:moe_gap}
\end{equation}
Whenever $2\|\Delta\mathbf{r}\|_\infty < \mathrm{gap}_k$, the Top-$k$ expert set is strictly invariant ($\widehat{S}_k = S_k$) and renormalized router-scaled weights $\mathbf{w}_{S_k}=\boldsymbol{\kappa}_{S_k}\odot\softmax(\mathbf{r}_{S_k})$ satisfy $\|\widehat{\mathbf{w}}-\mathbf{w}\|_1 \le \|\boldsymbol{\kappa}_{S_k}\|_\infty\|\Delta\mathbf{r}_{S_k}\|_\infty$. Conversely, $2\|\Delta\mathbf{r}\|_\infty \ge \mathrm{gap}_k$ is necessary for an expert swap, while whether a swap occurs depends on the relative perturbations of the competing boundary logits.
\end{proposition}

To measure blockwise key--value alignment directly from live activations with $0$~B of stored scalar overhead, we define \textbf{per-channel K--V collinearity}:
\begin{equation}
    \ckv(\bK, \bV) = \frac{1}{d} \sum_{j=1}^{d} \frac{\left|\sum_{t=1}^{N} K_{t,j} V_{t,j}\right|}{\sqrt{\left(\sum_{t=1}^{N} K_{t,j}^2\right)\left(\sum_{t=1}^{N} V_{t,j}^2\right) + \varepsilon}}, \qquad \varepsilon = 10^{-12}. \label{eq:ckv}
\end{equation}
Across $1{,}696$ global blocks ($N\in\{64,128,192,256\}$), untied Dense blocks span $\ckv\in[0.093,0.299]$ (mean $0.1901$, std $0.0261$) whereas tied MoE blocks span $\ckv\in[0.766,0.816]$ (remaining below $1.0$ due to Key \texttt{p-RoPE} and separate head normalizations), leaving a separation margin wider than $0.46$ around $\ckv=0.50$.

\FloatBarrier
\section{Method: The \texorpdfstring{\method}{Trans-KV} Streaming Quantizer}
\label{sec:method}

\method\ retains every global position and quantizes older blocks as they exit the recent window (Section~\ref{subsec:lifecycle}). Per-channel K--V collinearity $\ckv$ selects a family of candidate representations (Section~\ref{subsec:regime_schedule}). An on-device allocator distributes bits within each candidate, and causal prefix queries together with orthogonal probes score its reconstructed attention output (Section~\ref{subsec:pav_complexity}).

\subsection{Streaming Lifecycle and Delayed Causal Eviction}
\label{subsec:lifecycle}

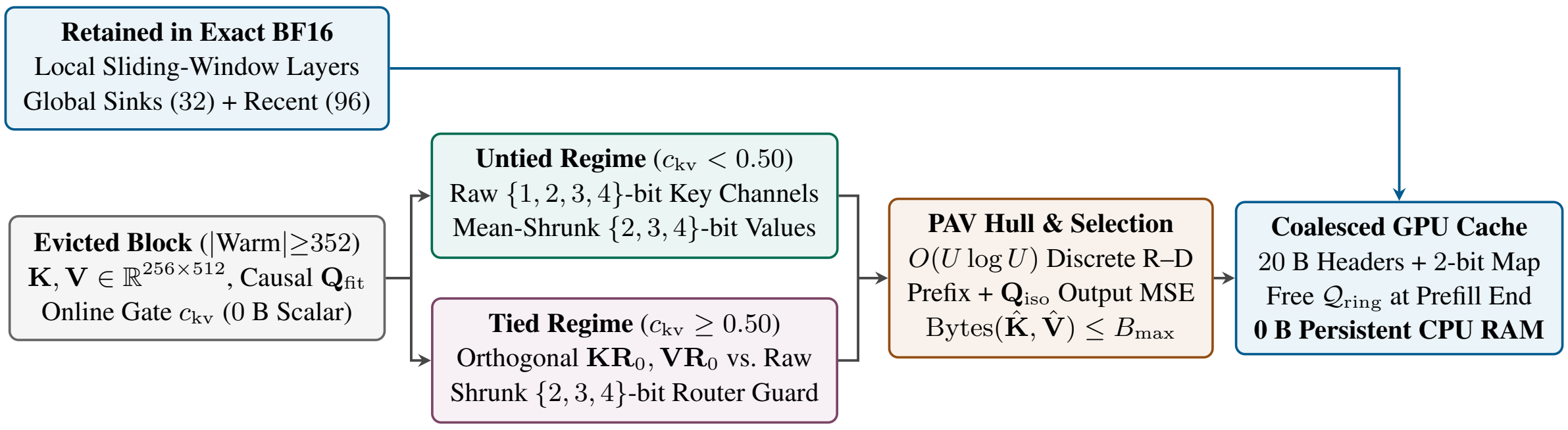
\begin{figure}[!ht]
\centering
\resizebox{0.96\linewidth}{!}{%
\begin{tikzpicture}[
    box/.style={rounded corners=3pt, draw=#1!80!black, fill=#1!8,
        line width=0.8pt, align=center,
        font=\footnotesize\linespread{1.05}\selectfont, inner xsep=6pt, inner ysep=5pt},
    wire/.style={line width=0.85pt, draw=black!72},
    flow/.style={wire,-{Stealth[length=4.3pt,width=4.3pt]}}
]
\definecolor{cBlue}{HTML}{0072B2}
\definecolor{cGreen}{HTML}{008765}
\definecolor{cPurple}{HTML}{99567D}
\definecolor{cOrange}{HTML}{B66017}

\node[box=cBlue,minimum width=4.05cm] (keep) at (0,1.72) {
    \textbf{Retained in Exact BF16}\\
    Local Sliding-Window Layers\\
    Global Sinks ($32$) + Recent ($96$)
};
\node[box=gray,minimum width=4.05cm] (block) at (0,-0.75) {
    \textbf{Evicted Block} ($|\text{Warm}|{\ge}352$)\\
    $\mathbf{K},\mathbf{V}\in\mathbb{R}^{256\times 512}$, Causal $\mathbf{Q}_{\mathrm{fit}}$\\
    Online Gate $c_{\mathrm{kv}}$ ($0$~B Scalar)
};
\node[box=cGreen,minimum width=4.30cm] (low) at (5.15,0.22) {
    \textbf{Untied Regime} ($c_{\mathrm{kv}}<0.50$)\\
    Raw $\{1,2,3,4\}$-bit Key Channels\\
    Mean-Shrunk $\{2,3,4\}$-bit Values
};
\node[box=cPurple,minimum width=4.30cm] (high) at (5.15,-1.72) {
    \textbf{Tied Regime} ($c_{\mathrm{kv}}\ge 0.50$)\\
    Orthogonal $\mathbf{K}\mathbf{R}_0,\mathbf{V}\mathbf{R}_0$ vs.\ Raw\\
    Shrunk $\{2,3,4\}$-bit Router Guard
};
\node[box=cOrange,minimum width=3.55cm] (select) at (10.05,-0.75) {
    \textbf{PAV Hull \& Selection}\\
    $O(U\log U)$ Discrete R--D\\
    Prefix + $\mathbf{Q}_{\mathrm{iso}}$ Output MSE\\
    $\mathrm{Bytes}(\hat{\mathbf{K}},\hat{\mathbf{V}})\le B_{\max}$
};
\node[box=cBlue,minimum width=3.15cm] (cache) at (14.15,-0.75) {
    \textbf{Coalesced GPU Cache}\\
    $20$~B Headers + $2$-bit Map\\
    Free $\mathcal{Q}_{\mathrm{ring}}$ at Prefill End\\
    \textbf{0~B Persistent CPU RAM}
};

\draw[flow,cBlue!80!black] (keep.east) -| (cache.north);
\coordinate (split) at (2.52,-0.75);
\draw[wire] (block.east) -- (split);
\draw[flow] (split) |- (low.west);
\draw[flow] (split) |- (high.west);
\coordinate (join) at (7.78,-0.75);
\draw[wire] (low.east) -| (join);
\draw[wire] (high.east) -| (join);
\draw[flow] (join) -- (select.west);
\draw[flow] (select.east) -- (cache.west);
\end{tikzpicture}%
}
\caption{\textbf{Compressing a history block before the next question.} Local windows, the first $32$ global positions, and at least $96$ recent positions remain in BF16. Once the recent window contains $352$ positions, the oldest $256$ can be encoded using prefix queries already observed after that block. Key--value alignment selects the candidate set. Reconstruction error on prefix queries and orthogonal probes selects the stored representation.}
\label{fig:framework}
\end{figure}

Figure~\ref{fig:framework} and Algorithm~\ref{alg:trans_kv} detail the streaming lifecycle of \method. Delaying eviction until $|\bK_{\mathrm{warm}}|\ge W_{\mathrm{rec}}+N=352$ pops the oldest $N=256$ rows only after at least $96$ subsequent tokens have produced post-block queries across all consumer layers. This yields strictly causal fitting queries $\bQ_{\mathrm{fit}}$ with zero future lookahead and allows the transient query ring $\mathcal{Q}_{\mathrm{ring}}$ to be freed to $0$~B once prefill finishes.

\begin{figure}[!ht]
\refstepcounter{alg}\label{alg:trans_kv}
\centering
\footnotesize
\renewcommand{\arraystretch}{1.12}
\begin{tabular}{@{}>{\raggedright\arraybackslash}p{\linewidth}@{}}
\toprule
\textbf{Algorithm~\thealg:} \textsc{Trans-KV} Zero-Calibration Dual-Regime Streaming Quantization \& Coalesced Decode ($S_{\mathrm{sink}}{=}32, W_{\mathrm{rec}}{=}96, N{=}256, d{=}512$, group sizes $g_k{=}g_v{=}64$; local sliding-window layers bypass in exact BF16) \\
\midrule
\textbf{State per global owner:} BF16 sinks $(\bK_{\mathrm{sink}},\bV_{\mathrm{sink}})$, BF16 warm FIFO $(\bK_{\mathrm{warm}},\bV_{\mathrm{warm}})$, cold packed list $\mathcal{C}_h$, transient causal query ring $\mathcal{Q}_{\mathrm{ring}}$ ($0$~B after prefill), shared device Walsh--Hadamard $\bR_0\in\R^{d\times d}$ ($\mathrm{seed}{=}0$, $1$~MiB).\par\vspace{2pt}
\textbf{1. Online Update \& Delayed Causal Eviction} (on chunk or decode step appending $(\bK_{\mathrm{new}},\bV_{\mathrm{new}})$ and consumer queries $\bQ_{\mathrm{new}}$):\par\vspace{1.2pt}
\hspace*{1.0em}(a) Fill $(\bK_{\mathrm{sink}},\bV_{\mathrm{sink}})$ up to $S_{\mathrm{sink}}{=}32$; append remaining $(\bK_{\mathrm{new}},\bV_{\mathrm{new}})$ to $(\bK_{\mathrm{warm}},\bV_{\mathrm{warm}})$ (starting at index $t_{\mathrm{warm\_start}}$) and queries $\bQ_{\mathrm{new}}$ at token positions $p > t_{\mathrm{warm\_start}}$ to $\mathcal{Q}_{\mathrm{ring}}$.\par\vspace{1.2pt}
\hspace*{1.0em}(b) \textbf{While} $|\bK_{\mathrm{warm}}| \ge W_{\mathrm{rec}} + N = 352$: pop oldest $N{=}256$ rows $(\bK,\bV)\in\R^{N\times d}$ ending at $t_{\mathrm{end}}$ ($\ge 96$ causal queries observed at $p > t_{\mathrm{end}}$). For each KV head $h \in \{1,\dots,H_{\mathrm{kv}}\}$:\par\vspace{1.2pt}
\hspace*{2.2em}(i) \emph{Query Extraction:} Gather up to $64$ causal positions $p > t_{\mathrm{end}}$ per consumer from $\mathcal{Q}_{\mathrm{ring}}$, expand under grouped-query attention (GQA; $\bQ_{\mathrm{full}}$, $M_{\mathrm{raw}}{=}|\bQ_{\mathrm{full}}|$), stride by $\max(1,\lfloor M_{\mathrm{raw}}/256\rfloor)$ to $\bQ_{\mathrm{fit}}\in\R^{M\times d}$ ($M{=}256$ on full interior horizons), scale $M_{\mathrm{iso}}{=}32$ rows of $\bR_0$ by $\|\bQ_{\mathrm{fit}}\|_F/\sqrt{M}\to\bQ_{\mathrm{iso}}$, and compute exact BF16 targets $\bo(\bQ_{\mathrm{fit}}),\bo(\bQ_{\mathrm{iso}})$.\par\vspace{1.2pt}
\hspace*{2.2em}(ii) \emph{Collinearity Gate ($0$~B scalar):} Compute $\ckv(\bK,\bV)$ (Eq.~\eqref{eq:ckv}); select Untied ($\ckv < 0.50$) or Tied ($\ckv \ge 0.50$) candidate pool at ceiling $B_{\max}(\mathrm{op})$ (Eq.~\eqref{eq:bmax}).\par\vspace{1.2pt}
\hspace*{2.2em}(iii) \emph{Live PAV Allocation \& Selection:} Evaluate per-unit BF16 squared errors $E_u(b)$ across $b\in\{1,2,3,4\}$ on raw/rotated axes, weight drops by shrunk $(\E[q_j^2],\E[a_t^2])$, iron via $O(U\log U)$ pool-adjacent-violators (PAV) regression + GPU \texttt{argsort} (Prop.~\ref{prop:pav_rd}), certify $\mathrm{Bytes}(\hat{\bK},\hat{\bV})\le B_{\max}(\mathrm{op})$, and pack $(\hat{\bK}^*,\hat{\bV}^*)=\arg\min \calL_{\mathrm{proxy}}$ (Eq.~\eqref{eq:proxy_loss}) into $\mathcal{C}_h$. Prune $\mathcal{Q}_{\mathrm{ring}}$ to $p > t_{\mathrm{end}}$.\par\vspace{2pt}
\textbf{2. Context Finalization (End of Prefill):} Free $\mathcal{Q}_{\mathrm{ring}}\leftarrow\varnothing$ ($0$~B persistent query state) and coalesce $\{\mathcal{C}_h\}_{h=1}^{H_{\mathrm{kv}}}\to\mathcal{C}_{\mathrm{coal}}$ into contiguous 3D bit-plane tensors with shared $20$~B axis headers and $\lceil H_{\mathrm{kv}}N_{\mathrm{blk}}/8\rceil$-byte rotation bitmap ($N_{\mathrm{blk}}$ cold blocks/head).\par\vspace{2pt}
\textbf{3. Autoregressive Decode:} Attend over $[\bK_{\mathrm{sink}} \,\|\, \mathrm{Unpack}(\mathcal{C}_{\mathrm{coal}}) \,\|\, \bK_{\mathrm{warm}}]$ (and Values); if generation reaches $|\bK_{\mathrm{warm}}|\ge 352$, Step~1(b) evicts seamlessly on device ($0$~B of persistent host KV state). \\
\bottomrule
\end{tabular}
\end{figure}

\subsection{Strict Byte Ceiling and Principled Dual-Regime Candidate Schedule}
\label{subsec:regime_schedule}

Keys are grouped along tokens ($g_k=64$) and Values along channels ($g_v=64$), storing $4$~B of BF16 $(\mathrm{lo},\mathrm{scale})$ metadata per group plus two $20$-byte axis headers ($40$~B, or $0.15625$ bytes per token per KV head, denoted \kvunit). Nominal budgets $\mathrm{op}\in\{320,384,448,480\}$~\kvunit, corresponding to $(\bar{b}_K,\bar{b}_V)\in\{(2,2),(2.5,2.5),(3,3),(3,3.5)\}$, enforce the per-block byte ceiling:
\begin{equation}
    B_{\max}(\mathrm{op}) = 40 + 4\,\frac{N}{g_k}\,d + 4\,N\,\frac{d}{g_v} + \operatorname{round}\!\left(\frac{Nd(\bar{b}_K+\bar{b}_V)}{8}\right), \label{eq:bmax}
\end{equation}
for instance $98{,}344$~B ($384.15625$~\kvunit) at $\mathrm{op}=384$. Variable-bit candidates pre-deduct packed $2$-bit width maps ($128$~B for Keys, $64$~B for Values) inside Eq.~\eqref{eq:bmax}, and coalescing $N_{\mathrm{blk}}$ cold blocks per head adds a $\lceil H_{\mathrm{kv}}N_{\mathrm{blk}}/8\rceil$-byte rotation bitmap ($<0.001\%$ of KV storage). Mean-shrunk weights $\widetilde{\mathbf{w}}(\mathbf{w},\lambda)=(1-\lambda)\mathbf{w}+\lambda\bar{w}\mathbf{1}$ ($\bar{w}=\frac{1}{U}\sum_{u=1}^U w_u$) and the prefix loss weight $w_f\in[0,1]$ (Eq.~\eqref{eq:proxy_loss}) follow three monotone rules across tiers:
\begin{enumerate}[leftmargin=*,itemsep=1.5pt,topsep=2pt]
    \item \textbf{Axis Stationarity Ordering ($\lambda_K \le \lambda_V$):} Stationary Key query energies ($\bQ_{\mathrm{full}}$) receive lighter shrinkage than rank-shifting Value weights ($\bQ_{\mathrm{fit}}$).
    \item \textbf{$1$-Bit Boundary Exposure in Untied Regime ($\ckv<0.50$):} Mixed-precision Keys use raw coordinates over $\{1,2,3,4\}$ bits, anchored against raw and rotated uniform fallbacks. At $320$~\kvunit\ (net $<2.0$ bits after map deduction, requiring $1$-bit Value slots), shrinkage rises to $(\lambda_K,\lambda_V)=(0.50,0.85)$ on rotated $\{1,2,3,4\}$-bit Values. At $384$~\kvunit, $\lambda_K=0$ preserves measured key-channel sensitivities, paired with $w_f=0.50$ probe regularization and $\lambda_V\in\{0.50,0.75\}$ over $\{2,3,4\}$-bit Values (plus a $3$-bit uniform anchor and one probe-screened $\{1,2,3,4\}$-bit Value candidate). At $448$ and $480$~\kvunit, $(\lambda_K,\lambda_V,w_f)=(0.30,0.75,0.70)$ pairs with raw and rotated $\{2,3,4\}$-bit Values (plus $\{2,3,4\}$-bit Keys at $448$~\kvunit).
    \item \textbf{Basis Symmetry in Tied Regime ($\ckv\ge 0.50$):} Kurtosis equalization under $\bR_0$ permits $\lambda_K=\lambda_V=0.30$ and $w_f=0.70$ across raw, Value-rotated, and jointly rotated $(\bK\bR_0,\bV\bR_0)$ $\{2,3,4\}$-bit bases at $\ge 384$~\kvunit\ ($\lambda_V{=}0.50$ at $320$~\kvunit), anchored by uniform $(2,2),(2,3),(3,3)$ baselines at $320$--$448$~\kvunit.
\end{enumerate}

\subsection{Online \texorpdfstring{$O(U\log U)$}{O(U log U)} PAV Concave-Hull Allocation and Amortized Complexity}
\label{subsec:pav_complexity}

\begin{proposition}[Exactness and Envelope Gap of $O(U\log U)$ PAV Bit Allocation]
\label{prop:pav_rd}
For unit $u\in\{1,\dots,U\}$ ($U{=}d$ for Keys, $U{=}N$ for Values), integer levels $\{b_0,\dots,b_0+K\}$ ($K\le 3$), weighted BF16 errors $f_u(k)=w_u E_u(b_0+k)$, integer bit-sum budget $B_{\mathrm{bit}}\in[Ub_0,U(b_0+K)]$, and global integer optimum $F^*_{\mathrm{int}}(B_{\mathrm{bit}}):=\min_{\sum_u(b_0+k_u)\le B_{\mathrm{bit}}}\sum_{u=1}^U f_u(k_u)$, let $\tilde{g}_{u,1}\ge\dots\ge\tilde{g}_{u,K}$ be the PAV isotonic regression of raw drops $g_{u,k}=f_u(k{-}1)-f_u(k)$ and $\tilde{F}_u(k)=f_u(0)-\sum_{j=1}^k\tilde{g}_{u,j}$ the lower convex envelope of $f_u$. Selecting the $\min(B_{\mathrm{bit}}-Ub_0,|\{(u,k):\tilde{g}_{u,k}>0\}|)$ largest positive $\tilde{g}_{u,k}$ with ties ordered by unit and then by increasing bit level yields increments $\hat{k}_u\in\{0,\dots,K\}$ in $O(U\log U)$ time and achieves \emph{exact global integer optimality} $\sum_u f_u(\hat{k}_u)=F^*_{\mathrm{int}}(B_{\mathrm{bit}})$ when all unit curves are discrete-convex or when the allocation ends on hull vertices for every unit. For non-convex curves, PAV splits at most one pooled segment of span $\le 3$ bits: $0\le\sum_u f_u(\hat{k}_u)-F^*_{\mathrm{int}}(B_{\mathrm{bit}})\le\max_{u,k}(f_u(k)-\tilde{F}_u(k))$.
\end{proposition}

In the dense-model diagnostic, $479{,}227$ of $479{,}232$ measured single-channel key error curves exhibited diminishing marginal gains; whereas that count inspects individual curves, the exact-optimality condition in Proposition~\ref{prop:pav_rd} applies jointly across all units in an allocation.

Byte-certified candidates are scored in post-softmax output space via
\begin{equation}
    \calL_{\mathrm{proxy}}(\hat{\bK},\hat{\bV}) = w_f\,\mathrm{MSE}\!\left(\hat{\bo}(\bQ_{\mathrm{fit}}),\bo(\bQ_{\mathrm{fit}})\right) + (1-w_f)\,\mathrm{MSE}\!\left(\hat{\bo}(\bQ_{\mathrm{iso}}),\bo(\bQ_{\mathrm{iso}})\right). \label{eq:proxy_loss}
\end{equation}
At $N{=}256$, $d{=}512$, and $M{+}M_{\mathrm{iso}}{=}288$, exact targets ($151.0$~MFLOPs), trial quantization with branchless PAV and \texttt{argsort} ($<16$~MFLOPs), cached-key candidate products ($75.5$~MFLOPs per unique $\hat{\bK}$ or $(\hat{\bK},\hat{\bV})$ pair), and fast Walsh--Hadamard butterflies ($Nd\log_2 d = 1.18$~MFLOPs) total $0.92$--$1.38$~GFLOPs per evicted head-block at $384$~\kvunit. Summed across all global owner-heads ($8$ Dense, $10$ MoE), amortized allocation requires $28.8$~MFLOPs/tok on Dense and $53.9$~MFLOPs/tok on MoE---$0.24\%$ and $0.40\%$ of estimated $128\text{K}$ prefill FLOPs ($12.1$ and $13.5$~GFLOPs/tok)---using $\le 19.5$--$24.0$~MiB of transient workspace that drops to $0$~B after prefill.

\FloatBarrier
\section{Experiments}
\label{sec:experiments}

We measure attention reconstruction at matched nominal budgets (Section~\ref{subsec:res_block_main}) and test downstream generation quality (Section~\ref{subsec:res_e2e}). Controlled ablations and a separate MoE replay examine sensitivity to bit allocation and changes in expert selection (Section~\ref{subsec:res_ablation_moe}). Single-request serving runs measure storage and latency at $64\text{K}$ and $128\text{K}$ tokens (Section~\ref{subsec:res_serving}).

\subsection{Experimental Setup, Baselines, and Finite-Sample Protocol}
\label{sec:methodology}

\paragraph{Models, Benchmarks, and Baselines.}
We evaluate \texttt{google/\allowbreak gemma-4-\allowbreak E4B-it} (Dense, single NVIDIA \texttt{A100-\allowbreak SXM4-\allowbreak 40GB}) and \texttt{google/\allowbreak gemma-4-\allowbreak 26B-\allowbreak A4B-it} ($128$-expert Top-$8$ MoE, single \texttt{A100-\allowbreak SXM4-\allowbreak 80GB})~\citep{gemma2026gemma4} in native \texttt{bfloat16} under deterministic greedy decoding. The block protocol admits $1{,}600$--$16{,}384$ context tokens, and the end-to-end protocol admits $1{,}200$--$16{,}384$. Baselines include our uniform KIVI-style two- and four-bit controls (KIVI-2/KIVI-4) ($g{=}32$)~\citep{liu2024kivi}, Uniform K2V2/K2V3/K3V3 ($g{=}64$), unconditional rotated Hadamard K2V3 ($g{=}64$), $4$-fold cross-validation (CV) trained $3$-feature Token-Mixed 4/2-bit, AttnSum-Mixed ($480/544$~\kvunit), and pre-query eviction/merging methods (KVzip~\citep{kim2025kvzip}, ridge-fitted KVzap~\citep{jegou2026kvzap}, Attention Matching~\citep{zweiger2026attentionmatching}; Appendix Table~\ref{tab:app_controls}). Benchmarks cover six equally weighted strata from LongBench~\citep{bai2024longbench}, QuALITY~\citep{pang2022quality}, and RULER~\citep{hsieh2024ruler}: Code Completion, Document QA, Multi-Hop QA, Summarization, Synthetic Variable Tracking, and Synthetic Retrieval.

\paragraph{Split Isolation and Distribution-Free Finite-Sample Testing (Family-Wise Error Rate $\mathrm{FWER}\le 0.0125$).}
All parameters, sample sizes, and margins were frozen prior to held-out runs, retiring $1{,}826$ prior contexts via exact-text, sentence/paragraph hash, and $40$-word-strided $80$-word shingle filtering (Appendix Table~\ref{tab:app_progression}). The evaluation comprises (i)~$144$ held-out block sources per architecture ($2{,}880$ paired comparisons); (ii)~$960$ Dense and $840$ paired MoE held-out end-to-end sources across $7$ methods ($12{,}600$ CUDA runs); (iii)~$936$ Dense blocks, $86$ MoE router contexts ($140{,}010$ gating sites), and $54$ multi-length sources ($8\text{K}$--$64\text{K}$) for development diagnostics; and (iv)~$20$ single-GPU $64\text{K}/128\text{K}$ serving runs. A post-hoc stride-$1$ audit ($60/70 = 85.7\%$ of unaligned $\ge 80$-word pairs were standard Apache/MIT/GPL license headers in LongBench code-completion (\texttt{LCC}), with $0$ dev/scorer overlaps) re-verified all endpoints on $138$ block and $828/738$ end-to-end sources. At one-sided $\alpha=0.0125$ ($98.75\%$ bounds; proofs in Appendix~\ref{app:proofs}), bounded means invert a $12$-point betting e-value~\citep{waudbysmith2024betting}, MoE pooled $10\%$ trimmed means integrate a Hoeffding-dominated Beta quantile envelope~\citep[Theorem~4]{hoeffding1956}, excess severe drops ($\Delta\text{Task}\le -0.50$) invert the exact Chernoff--Kullback--Leibler (KL) bound~\citep{chernoff1952measure}, and $6$-step fixed-sequence gatekeeping~\citep{berger1982iut,marcus1976closed} bounds $\mathrm{FWER}\le 0.0125$.

\subsection{Block-Level Rate--Distortion Comparisons}
\label{subsec:res_block_main}

Measuring bounded pairwise relative gain $G = (e_{\mathrm{ref}} - e_{\mathrm{TK}})/(e_{\mathrm{ref}} + e_{\mathrm{TK}}) \in [-1,1]$ on full-context attention NMSE $e$ across all four budget tiers on the $144$-context held-out split (Table~\ref{tab:g1_block}), \method\ rejects all $20/20$ null hypotheses ($1{,}440/1{,}440$ MoE source wins; $1{,}433/1{,}440$ Dense wins; $2{,}873/2{,}880 = 99.76\%$ overall). At $384$~\kvunit, \texttt{Trans-KV-384} lowers geometric-mean full-context attention NMSE by $2.84\times$ on Dense and $5.33\times$ on MoE relative to equal-budget KIVI-2 ($g{=}32$), exceeding the prespecified aggregate targets of $1.5\times$ and $2.0\times$, with positive mean gain across all six task strata. At $448$ and $480$~\kvunit, \method\ reduces error relative to trained \texttt{Token-Mixed 4/2-bit} by $2.40\times$--$2.45\times$ on Dense and $4.47\times$--$4.54\times$ on MoE, and at $480$~\kvunit\ it outperforms the higher-budget $544$~\kvunit\ \texttt{AttnSum-Mixed} baseline by $2.28\times$ and $4.69\times$.

\begin{table}[!ht]
\centering
\caption{\textbf{Held-out block-level full-context attention reconstruction across $144$ paired contexts per model ($256$-token single-block perturbation, $128$ unseen queries/consumer layer; nominal budget in \kvunit).} LB denotes one-sided $98.75\%$ lower bound on $G$, and W/L denotes source-level wins/losses. All $\mathbf{20/20}$ comparisons reject $H_0$ at one-sided $\alpha=0.0125$, winning $\mathbf{2{,}873/2{,}880}$ ($99.76\%$) pairs.}
\label{tab:g1_block}
\footnotesize
\setlength{\tabcolsep}{3.5pt}
\resizebox{\linewidth}{!}{%
\begin{tabular}{@{}clrrrrrr@{}}
\toprule
\multirow{2}{*}{\textbf{Tier}} & \multirow{2}{*}{\textbf{Baseline Quantizer}} & \multicolumn{3}{c}{\textbf{Dense (\texttt{Gemma-4-E4B-it}, $N{=}144$)}} & \multicolumn{3}{c}{\textbf{MoE (\texttt{Gemma-4-26B-A4B-it}, $N{=}144$)}} \\
\cmidrule(lr){3-5}\cmidrule(lr){6-8}
 & & Mean $G$ & 98.75\% LB & NMSE Ratio (W/L) & Mean $G$ & 98.75\% LB & NMSE Ratio (W/L) \\
\midrule
320 & Uniform K2V2 ($g{=}64$) & $+0.0872$ & $\mathbf{+0.0518}$ & $1.19\times$ (144/0) & $+0.3675$ & $\mathbf{+0.3224}$ & $2.17\times$ (144/0) \\
384 & KIVI-2 ($g{=}32$) & $+0.4747$ & $\mathbf{+0.4248}$ & $\mathbf{2.84\times}$ (144/0) & $+0.6799$ & $\mathbf{+0.6248}$ & $\mathbf{5.33\times}$ (144/0) \\
384 & Uniform K2V3 ($g{=}64$) & $+0.2447$ & $\mathbf{+0.2010}$ & $1.65\times$ (140/4) & $+0.6159$ & $\mathbf{+0.5622}$ & $4.28\times$ (144/0) \\
384 & Hadamard K2V3 ($g{=}64$) & $+0.2805$ & $\mathbf{+0.2356}$ & $1.79\times$ (142/2) & $+0.3159$ & $\mathbf{+0.2704}$ & $1.93\times$ (144/0) \\
448 & Uniform K3V3 ($g{=}64$) & $+0.2215$ & $\mathbf{+0.1802}$ & $1.57\times$ (144/0) & $+0.4255$ & $\mathbf{+0.3786}$ & $2.49\times$ (144/0) \\
448 & Token-Mixed 4/2-bit (448) & $+0.4169$ & $\mathbf{+0.3695}$ & $2.45\times$ (144/0) & $+0.6323$ & $\mathbf{+0.5790}$ & $4.47\times$ (144/0) \\
480 & Uniform K3V3 ($g_k/g_v{=}64/32$) & $+0.2962$ & $\mathbf{+0.2532}$ & $1.85\times$ (144/0) & $+0.4836$ & $\mathbf{+0.4352}$ & $2.88\times$ (144/0) \\
480 & Token-Mixed 4/2-bit (480) & $+0.4072$ & $\mathbf{+0.3593}$ & $2.40\times$ (144/0) & $+0.6362$ & $\mathbf{+0.5828}$ & $4.54\times$ (144/0) \\
480 & AttnSum-Mixed (480) & $+0.4351$ & $\mathbf{+0.3831}$ & $2.60\times$ (144/0) & $+0.6914$ & $\mathbf{+0.6360}$ & $5.57\times$ (144/0) \\
480 & AttnSum-Mixed (544) & $+0.3830$ & $\mathbf{+0.3323}$ & $2.28\times$ (143/1) & $+0.6439$ & $\mathbf{+0.5898}$ & $4.69\times$ (144/0) \\
\bottomrule
\end{tabular}%
}
\end{table}

\subsection{End-to-End Generation Quality and Confirmation}
\label{subsec:res_e2e}

All $6/6$ pre-registered primary endpoints pass consecutively at one-sided FWER $\alpha=0.0125$, and post-hoc unaligned $\ge 80$-word deduplication confirms identical decisions across all six steps (Figure~\ref{fig:confirmation}a, Tables~\ref{tab:g2_sequence} and~\ref{tab:g2_methods}; per-stratum breakdown in Appendix Table~\ref{tab:app_strata}):
\begin{itemize}[leftmargin=*,itemsep=2pt,topsep=2pt]
    \item \textbf{Greedy Sequence Agreement and Task Non-Inferiority:} At $384$~\kvunit, \texttt{Trans-KV-384} raises exact greedy token-ID sequence agreement over KIVI-2 by $+4.77$~pp on Dense ($122$ wins, $785$ ties, $53$ losses; lower bound (LB) $+0.007831>0$) and $+7.64$~pp on MoE (LB $+0.032949>0$), and improves over \texttt{Uniform K2V3} by $+4.17$~pp on Dense (LB $+0.004887$) and $+7.74$~pp on MoE (LB $+0.033438$). At $448$~\kvunit, \texttt{Trans-KV-448} improves MoE sequence agreement over \texttt{Token-Mixed 4/2-bit} by $+4.55$~pp (LB $+0.001976>0$; task $+0.0104$) and confirms task non-inferiority relative to Full BF16 on both the Dense raw mean ($\Delta=-0.0006$, LB $-0.013486>-0.02$; Dense pooled and Bonferroni trimmed LBs $-0.000745$ and $-0.006172$; Common Words Extraction, \texttt{RULER-CWE}, first-query $Q_1$ LB $-0.013540$) and the MoE pooled $10\%$ trimmed mean (trimmed $+0.000203$, LB $-0.001322>-0.02$; untrimmed raw MoE LB $-0.014062>-0.02$). Evaluated separately across the six strata ($n=140$ per stratum at $\alpha/6=0.00208$), the conservative Bonferroni order-statistic union bound is $-0.022095$. Both configurations remain within $0.0017$ of BF16 in macro task score, while stepping from $384$ to $448$~\kvunit\ lowers gold-answer negative log-likelihood (NLL), block NMSE, and router $L_1$ drift, and halves severe MoE score drops from six to three.
    \item \textbf{Tail Stability and Gold NLL Fidelity:} On MoE, \texttt{Trans-KV-448} incurs $3$ severe drops across $840$ contexts (all single-line code alternatives and zero retrieval drops), compared with $6$ drops for $4$-bit KIVI-4 at $640$~\kvunit\ ($1$ shared; net $-3/840$, conservative excess rate $2/840$ with Chernoff--KL upper bound (UB) $+0.011257<+0.03$), $14$ for KIVI-2, and $15$ for Uniform K2V3. On Dense $\Delta\text{NLL}$, \texttt{Trans-KV-384} lowers KIVI-2 degradation by $72.8\%$ ($+0.0991\to +0.0269$), and \texttt{Trans-KV-448} ($+0.0041$) improves slightly on $4$-bit KIVI-4 ($+0.0054$) while using $30\%$ fewer block bytes. On MoE, KIVI-2's negative mean $\Delta\text{NLL}$ ($-0.0164$, median $0.0000$) arises from $2$-bit noise smoothing sharp wrong-token peaks while losing $6.16$~pp on multi-step variable tracking ($0.4848\to 0.4232$), where \texttt{Trans-KV-384} reaches $0.4857$.
\end{itemize}

\begin{figure}[!ht]
\centering
\begin{minipage}[b]{0.535\linewidth}
\centering
\resizebox{\linewidth}{!}{%
\begin{tikzpicture}
\definecolor{cAXQ}{HTML}{0072B2}
\definecolor{cDedup}{HTML}{56B4E9}
\definecolor{cMoE}{HTML}{009E73}
\definecolor{cThresh}{HTML}{D55E00}
\begin{axis}[
    set layers,
    width=7.1cm,
    height=5.2cm,
    xbar=1.2pt,
    bar width=4.8pt,
    xlabel={Estimate \& One-Sided $98.75\%$ Finite-Sample Bound},
    symbolic y coords={Cm,Bm,Ad,H1d},
    ytick={Cm,Bm,Ad,H1d},
    yticklabels={{MoE Exc.\ Drops {\tiny($\text{UB}{<}{+}.03$)}},{MoE Trim.\ NI {\tiny($\text{LB}{>}{-}.02$)}},{Dense Raw NI {\tiny($\text{LB}{>}{-}.02$)}},{Dense Agr.\ {\tiny($\text{LB}{>}0$)}}},
    xmin=-0.029, xmax=0.058,
    scaled x ticks=false,
    xtick={-0.02,0,0.02,0.04},
    xticklabel style={/pgf/number format/fixed,/pgf/number format/precision=2},
    enlarge y limits=0.22,
    grid=major,
    major grid style={gray!20},
    tick label style={font=\scriptsize},
    label style={font=\footnotesize},
    legend columns=2,
    legend style={
        font=\scriptsize,
        at={(0.5,1.03)},
        anchor=south,
        draw=gray!45,
        fill=gray!4,
        column sep=5pt,
        cells={anchor=west}
    },
]
\begin{pgfonlayer}{axis background}
\draw[black!50, thin] (axis cs:0,{[normalized]-0.55}) -- (axis cs:0,{[normalized]3.55});
\draw[cThresh, dashed, line width=0.9pt] (axis cs:-0.02,{[normalized]0.55}) -- (axis cs:-0.02,{[normalized]2.40});
\draw[cThresh, dotted, line width=0.95pt] (axis cs:0.03,{[normalized]-0.45}) -- (axis cs:0.03,{[normalized]0.45});
\end{pgfonlayer}

\addplot[fill=cAXQ!85, draw=cAXQ!95!black] coordinates {
    (0.011257,Cm) (-0.001322,Bm) (-0.013486,Ad) (0.007831,H1d)
};
\addlegendentry{Frozen Bound ($960/840$)}

\addplot[fill=cDedup!75, draw=cAXQ!80!black] coordinates {
    (0.012805,Cm) (-0.001170,Bm) (-0.015579,Ad) (0.006329,H1d)
};
\addlegendentry{Unaligned-Dedup Bound}

\addplot[only marks, line legend, mark=diamond*, mark size=2.4pt, color=cMoE!90!black] coordinates {
    (-0.003571,Cm) (0.000203,Bm) (-0.000634,Ad) (0.047743,H1d)
};
\addlegendentry{Point Estimate}

\addplot[only marks, line legend, mark=*, mark size=2.2pt, mark options={draw=black,fill=white,line width=0.8pt}] coordinates {
    (0.002381,Cm)
};
\addlegendentry{Trans-KV-Only Rate}

\node[font=\tiny, text=cThresh, fill=white, inner sep=1pt, anchor=west] at (axis cs:-0.0192,{[normalized]2.48}) {NI Margin $-0.02$};
\node[font=\tiny, text=cThresh, fill=white, inner sep=1pt, anchor=west] at (axis cs:0.0308,{[normalized]0.0}) {Cap $+0.03$};
\end{axis}
\end{tikzpicture}%
}

\vspace{1pt}
{\footnotesize \textbf{(a) End-to-End Primary Bounds \& Deduplication Check}}
\end{minipage}\hfill
\begin{minipage}[b]{0.435\linewidth}
\centering
\resizebox{\linewidth}{!}{%
\begin{tikzpicture}
\definecolor{cAXQ}{HTML}{0072B2}
\definecolor{cMoE}{HTML}{009E73}
\begin{axis}[
    width=7.3cm,
    height=5.0cm,
    ybar=1.2pt,
    bar width=5.2pt,
    enlarge x limits=0.14,
    xlabel={Compression / Eviction Method},
    ylabel={64K Blind NIAH Accuracy $\uparrow$},
    symbolic x coords={Full,V3L0,V3L2,KVzip,KVzap,AM},
    xtick={Full,V3L0,V3L2,KVzip,KVzap,AM},
    xticklabels={Full,{Mix\\[-2pt]576},{Mix\\[-2pt]448},KVzip,KVzap,AM},
    x tick label style={align=center, font=\scriptsize},
    ymin=0, ymax=1.15,
    ytick={0,0.25,0.5,0.75,1.0},
    grid=major,
    major grid style={gray!20},
    tick label style={font=\scriptsize},
    label style={font=\footnotesize},
    legend columns=1,
    legend style={
        font=\scriptsize,
        at={(0.5,1.03)},
        anchor=south,
        draw=gray!45,
        fill=gray!4,
        column sep=6pt,
        cells={anchor=west}
    },
]
\addplot[fill=cAXQ!82, draw=cAXQ!95!black] coordinates {
    (Full,1.00) (V3L0,1.00) (V3L2,1.00) (KVzip,0.25) (KVzap,0.00) (AM,0.00)
};
\addlegendentry{Dense (\texttt{Gemma-4-E4B-it})}
\addplot[fill=cMoE!82, draw=cMoE!95!black] coordinates {
    (Full,1.00) (V3L0,1.00) (V3L2,1.00) (KVzip,0.25) (KVzap,0.00) (AM,0.00)
};
\addlegendentry{Sparse MoE (\texttt{Gemma-4-26B-A4B-it})}
\end{axis}
\end{tikzpicture}%
}

\vspace{1pt}
{\footnotesize \textbf{(b) Controlled 64K Blind Retrieval Boundary}}
\end{minipage}
\vspace{0pt}
\caption{\textbf{Generation-quality tests and a blind retrieval diagnostic.} (a)~Points show estimates and bars show $98.75\%$ one-sided bounds on the frozen ($960$ Dense, $840$ MoE) and deduplicated ($828$, $738$) context sets. The top three rows use lower bounds. The bottom row gives the upper bound for severe drops unique to \textsc{Trans-KV} ($2/840$, open circle). (b)~On four questions from two $64\text{K}$ contexts per model, the slot-preserving 4/2-bit prototypes answered all four correctly. The tested eviction and merging configurations answered zero or one.}
\label{fig:confirmation}
\end{figure}
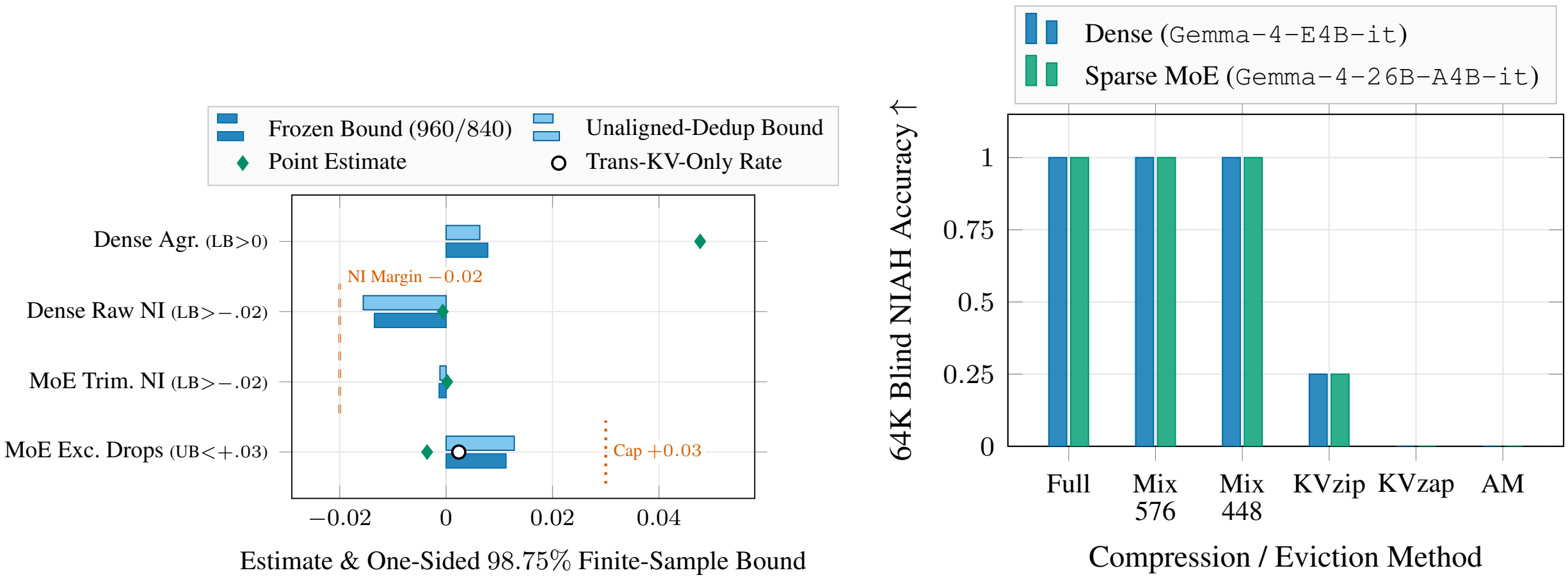

\begin{table}[!ht]
\centering
\caption{\textbf{Pre-registered $6$-step fixed-sequence confirmation, unaligned $\ge 80$-word deduplication sensitivity check, and co-reported architectural contrasts (one-sided FWER $\alpha=0.0125$, $98.75\%$ bounds; IUT: intersection--union test; NR: conservative non-rejection).}}
\label{tab:g2_sequence}
\footnotesize
\setlength{\tabcolsep}{4pt}
\renewcommand{\arraystretch}{1.05}
\begin{tabularx}{\linewidth}{@{}cl>{\raggedright\arraybackslash}Xrrrc@{}}
\toprule
\textbf{Step} & \textbf{Arch.} & \textbf{Endpoint ($N_{\mathrm{frozen}}\to N_{\mathrm{dedup}}$)} & \textbf{Criterion} & \textbf{Frozen Bound} & \textbf{Dedup Bound} & \textbf{Status} \\
\midrule
1 & Dense & 10-pair block NMSE gain IUT ($\min\text{LB}$, $144\to 138$) & $>0.0000$ & $\mathbf{+0.051792}$ & $\mathbf{+0.050211}$ & \textbf{CONFIRMED} \\
2 & MoE & 10-pair block NMSE gain IUT ($\min\text{LB}$, $144\to 138$) & $>0.0000$ & $\mathbf{+0.270409}$ & $\mathbf{+0.265634}$ & \textbf{CONFIRMED} \\
3 & Dense & Trans-KV-384 vs.\ KIVI-2 sequence agreement ($960\to 828$) & $>0.0000$ & $\mathbf{+0.007831}$ & $\mathbf{+0.006329}$ & \textbf{CONFIRMED} \\
4 & Dense & Trans-KV-448 vs.\ Full BF16 raw task score ($960\to 828$) & $>-0.0200$ & $\mathbf{-0.013486}$ & $\mathbf{-0.015579}$ & \textbf{CONFIRMED} \\
5 & MoE & Trans-KV-448 vs.\ Full BF16 10\% pooled trim ($840\to 738$) & $>-0.0200$ & $\mathbf{-0.001322}$ & $\mathbf{-0.001170}$ & \textbf{CONFIRMED} \\
6 & MoE & Trans-KV-448 vs.\ KIVI-4 excess severe drops ($840\to 738$) & $<+0.0300$ & $\mathbf{+0.011257}$ & $\mathbf{+0.012805}$ & \textbf{CONFIRMED} \\
\midrule
Co-rep. & MoE & Trans-KV-384 vs.\ KIVI-2 sequence agreement ($840$) & $>0.0000$ & $+0.032949$ & --- & PASS \\
Co-rep. & MoE & Trans-KV-448 vs.\ Full BF16 raw task score ($840$) & $>-0.0200$ & $-0.014062$ & --- & PASS \\
Co-rep. & Dense & Trans-KV-448 vs.\ KIVI-4 excess severe drops ($960$) & $<+0.0300$ & $+0.013622$ & --- & PASS \\
Co-rep. & MoE & 6-stratum Bonferroni trimmed union ($140$/stratum, $\alpha/6$) & $>-0.0200$ & $-0.022095$ & --- & Conserv.\ NR \\
\bottomrule
\end{tabularx}
\end{table}

\begin{table}[!t]
\centering
\caption{\textbf{End-to-end held-out performance across all $7$ methods (Dense $N{=}960$, MoE $N{=}840$; $12{,}600$ CUDA runs; budget in \kvunit).} Paired differences vs.\ Full BF16 computed before rounding (unrounded MoE $\Delta\text{Task}$ for Trans-KV-384 is $-7\times 10^{-6}$). Best compressed values in \textbf{bold}, second-best \underline{underlined}.}
\label{tab:g2_methods}
\footnotesize
\setlength{\tabcolsep}{4pt}
\resizebox{\linewidth}{!}{%
\begin{tabular}{@{}lrrrrrrrrr@{}}
\toprule
\multirow{2}{*}{\textbf{Method}} & \multirow{2}{*}{\textbf{Tier}} & \multicolumn{4}{c}{\textbf{Dense ($N{=}960$)}} & \multicolumn{4}{c}{\textbf{MoE ($N{=}840$)}} \\
\cmidrule(lr){3-6}\cmidrule(l){7-10}
 & & Task $\uparrow$ & $\Delta$Task $\uparrow$ & Drops $\downarrow$ & $\Delta$NLL $\downarrow$ & Task $\uparrow$ & $\Delta$Task $\uparrow$ & Drops $\downarrow$ & $\Delta$NLL $\downarrow$ \\
\midrule
Full BF16 & 2048 & $0.5350$ & $0.0000$ & $0$ & $0.0000$ & $0.6004$ & $0.0000$ & $0$ & $0.0000$ \\
KIVI-2 ($g{=}32$) & 384 & $0.5324$ & $-0.0026$ & $6$ & $+0.0991$ & $0.5859$ & $-0.0145$ & $14$ & $\mathbf{-0.0164}$ \\
Uniform K2V3 ($g{=}64$) & 384 & $0.5325$ & $-0.0025$ & $9$ & $+0.0521$ & $0.5812$ & $-0.0192$ & $15$ & $-0.0029$ \\
\textbf{Trans-KV-384 (Ours)} & \textbf{384} & $\mathbf{0.5367}$ & $\mathbf{+0.0017}$ & \underline{$4$} & $+0.0269$ & $\mathbf{0.6003}$ & $\mathbf{0.0000}$ & \underline{$6$} & $-0.0019$ \\
Token-Mixed 4/2-bit & 448 & \underline{$0.5366$} & \underline{$+0.0017$} & $5$ & $+0.0082$ & $0.5894$ & $-0.0110$ & $10$ & $+0.0165$ \\
\textbf{Trans-KV-448 (Ours)} & \textbf{448} & $0.5343$ & $-0.0006$ & \underline{$4$} & $\mathbf{+0.0041}$ & \underline{$0.5998$} & \underline{$-0.0006$} & $\mathbf{3}$ & \underline{$-0.0113$} \\
KIVI-4 ($g{=}32$, 4-bit) & 640 & $0.5358$ & $+0.0008$ & $\mathbf{0}$ & \underline{$+0.0054$} & $0.5958$ & $-0.0046$ & \underline{$6$} & $+0.0020$ \\
\bottomrule
\end{tabular}%
}
\end{table}

\subsection{Mechanistic and Ablation Studies: Slot Retention, Sensitivity, and MoE Routing}
\label{subsec:res_ablation_moe}

\paragraph{Slot Retention and Axis Sensitivity Ablations.}
Quantizing $O(1)$ local sliding-window layers degrades multi-hop QA and $32\text{K}$ retrieval by $0.083$--$0.125$, while recursive Post-RoPE slot merging at $32\text{K}$ ($4.27{:}1$ merge ratio) lowers macro scores by $0.4301$ on Dense and $0.4466$ on MoE and uses $192.1$--$260.1$~MiB of CPU RAM. Under blind $64\text{K}$ RULER Needle-in-a-Haystack (NIAH) retrieval at matched GPU KV budgets (${\sim}253$~MiB Dense, ${\sim}492$~MiB MoE; Figure~\ref{fig:confirmation}b), the KVzip control answers one of four questions per model correctly, whereas the ridge-fitted KVzap proxy and the Attention Matching control answer none; the slot-preserving $4/2$-bit prototypes (\texttt{Mix-576} and \texttt{Mix-448} at $576$ and $448$~\kvunit) answer all four with zero host-side KV state. Across $936$ Dense blocks, prefix versus unseen-query $\log\E[q_j^2]$ reaches median Pearson correlation $0.8185$ ($[+0.5142,+0.9556]$, positive on every block), whereas Value $\E[a_t^2]$ reaches median Spearman $0.7594$ (max $+0.9756$) and falls to $-0.1778$ across $5$ rank-inverted blocks. On $760$ development blocks (Figure~\ref{fig:ablation_prog}a, Appendix Table~\ref{tab:app_ablation}), removing sensitivity weights inflates whole-context NMSE by $+75.1\%$ ($0.001908\to 0.003340$), disallowing $1$-bit Key channels raises Attention KL ($0.03021$ vs.\ $0.02686$), and adding the Value $2$-bit floor, $75\%$ shrinkage, and $\bQ_{\mathrm{iso}}$ probes raises the Dense $448$~\kvunit\ gain LB from $-0.0029$ to $+0.1802$ across disjoint splits (Figure~\ref{fig:ablation_prog}b).

\begin{figure}[t]
\centering
\begin{minipage}[b]{0.54\linewidth}
\centering
\resizebox{\linewidth}{!}{%
\begin{tikzpicture}
\definecolor{cAXQ}{HTML}{0072B2}
\definecolor{cUnif}{HTML}{D55E00}
\definecolor{cMoE}{HTML}{009E73}
\definecolor{cGray}{HTML}{777777}
\begin{axis}[
    width=7.1cm,
    height=5.55cm,
    xbar=1.2pt,
    bar width=6.2pt,
    xlabel={Whole-Context Attention Output NMSE ($\times 10^{-3}$) $\downarrow$},
    symbolic y coords={Oracle,Joint,Diag,Strict,Unw,RotK2V3,KIVI2},
    ytick={Oracle,Joint,Diag,Strict,Unw,RotK2V3,KIVI2},
    yticklabels={
        Oracle Future (diag.),
        Joint Jacobian $\gamma_{tj}$,
        \textbf{Causal $(\mathbb{E}[q_j^2],\mathbb{E}[a_t^2])$},
        \textbf{Strict 384 B (w/ map)},
        Unweighted ($w_u\equiv 1$),
        Hadamard K2V3,
        KIVI-2 ($g{=}32$)
    },
    xmin=0, xmax=6.35,
    enlarge y limits=0.11,
    grid=major,
    major grid style={gray!20},
    tick label style={font=\scriptsize},
    label style={font=\footnotesize},
    nodes near coords,
    every node near coord/.append style={font=\tiny, anchor=west, /pgf/number format/fixed, /pgf/number format/fixed zerofill, /pgf/number format/precision=2},
]
\addplot[fill=cAXQ!82, draw=cAXQ!95!black] coordinates {
    (1.03,Oracle) (1.90,Joint) (1.91,Diag) (1.96,Strict) (3.34,Unw) (3.55,RotK2V3) (5.55,KIVI2)
};
\end{axis}
\end{tikzpicture}%
}

\vspace{1pt}
{\footnotesize \textbf{(a) 760-Block Sensitivity \& Basis Ablation ($N{=}64$, 384 B)}}
\end{minipage}\hfill
\begin{minipage}[b]{0.435\linewidth}
\centering
\resizebox{\linewidth}{!}{%
\begin{tikzpicture}
\definecolor{cAXQ}{HTML}{0072B2}
\definecolor{cMoE}{HTML}{009E73}
\definecolor{cThresh}{HTML}{D55E00}
\begin{axis}[
    set layers,
    width=7.2cm,
    height=5.15cm,
    xlabel={Progressive Design Stage (Disjoint $144$/arch Splits)},
    ylabel={98.75\% One-Sided Gain LB $\uparrow$},
    symbolic x coords={s1,s2,s3,s4,s5},
    xtick={s1,s2,s3,s4,s5},
    xticklabels={Raw,+$c_{\mathrm{kv}}$\!/H,+320S,+V-Flr,Held-out},
    ymin=-0.20, ymax=0.70,
    grid=major,
    major grid style={gray!20},
    tick label style={font=\scriptsize},
    label style={font=\footnotesize},
    legend columns=2,
    legend style={
        font=\scriptsize,
        at={(0.5,1.03)},
        anchor=south,
        draw=gray!45,
        fill=gray!4,
        column sep=4pt,
        cells={anchor=west}
    },
]
\begin{pgfonlayer}{axis background}
\draw[cThresh, dashed, line width=0.9pt] (axis cs:s1,0) -- (axis cs:s5,0);
\end{pgfonlayer}

\addplot[color=cMoE, mark=*, mark size=2.0pt, line width=1.35pt] coordinates {
    (s1,0.2747) (s2,0.6184) (s3,0.6136) (s4,0.6235) (s5,0.6248)
};
\addlegendentry{MoE 384}

\addplot[color=cAXQ, mark=square*, mark size=1.9pt, line width=1.35pt] coordinates {
    (s1,0.2247) (s2,0.2531) (s3,0.2371) (s4,0.4291) (s5,0.4248)
};
\addlegendentry{Dense 384}

\addplot[color=cAXQ!65!black, dashed, mark=triangle*, mark size=2.1pt, line width=1.1pt] coordinates {
    (s1,-0.0131) (s2,0.0109) (s3,-0.0029) (s4,0.1800) (s5,0.1802)
};
\addlegendentry{Dense 448}

\addplot[color=cThresh, dotted, mark=diamond*, mark size=2.1pt, line width=1.15pt] coordinates {
    (s1,-0.1640) (s2,-0.1380) (s3,0.0090) (s4,0.0485) (s5,0.0518)
};
\addlegendentry{Dense 320}
\end{axis}
\end{tikzpicture}%
}

\vspace{1pt}
{\footnotesize \textbf{(b) 98.75\% Lower Bounds Across Disjoint Splits}}
\end{minipage}
\vspace{3pt}
\caption{\textbf{Sensitivity weighting and candidate selection.} (a)~On $760$ dense-model development blocks, removing query and attention weights raises whole-context NMSE from $0.00191$ to $0.00334$ at the same bit widths. Diagonal and joint-Jacobian weighting yield errors within $0.7\%$ of each other. (b)~Successive configurations were evaluated on different splits of $144$ contexts per model. The last two groups use the same frozen operator on separate splits.}
\label{fig:ablation_prog}
\end{figure}

\paragraph{Rotation Reversal and 30-Layer MoE Router Attribution.}
Holding $g_k{=}g_v{=}64$ and $(2,3)$-bit widths fixed at $384$~\kvunit, Walsh--Hadamard rotation reduces tied MoE NMSE by $2.21\times$ ($0.007133\to 0.003224$, $144/144$ wins, with \texttt{Trans-KV-\allowbreak 384} reaching $0.001666$, a further $1.93\times$ reduction), yet increases untied Dense NMSE by $+8.1\%$ ($0.006093\to 0.006589$, $117/144$ losses, whereas \texttt{Trans-KV-\allowbreak 384} reaches $0.003682$, $1.79\times$ lower than rotated K2V3). Across all $30$ MoE layers (Figure~\ref{fig:moe_router}, Table~\ref{tab:moe_router}), pre-global local layers ($L_0$--$L_4$) exhibit exact $0.0000$ flips. Because native $\mathrm{gap}_8$ has median $3/64$ ($10$th percentile $0.0000$ exact BF16 ties), the expert-set flip rate in the narrowest margin quartile ($\text{Q1}<1/64$) is $4.61\times$--$5.54\times$ that in the widest quartile ($\text{Q4}\ge 3/32$). Across active layers ($L_5$--$L_{29}$), \texttt{Trans-KV-\allowbreak 384} lowers router logit root-mean-square error (RMSE) from $0.0842$ to $0.0588$ ($0.0476$ at $448$~\kvunit), cuts early/late ($L_5$--$L_{14}$/$L_{15}$--$L_{29}$) set flips from $35.03\%/56.38\%$ to $23.30\%/44.03\%$, and reduces effective Top-$8$ weight $L_1$ drift by $30.40\%$ ($0.1896\to 0.1320$) relative to KIVI-2 ($26.51\%$ lower at $448$~\kvunit\ relative to Token-Mixed).

\begin{figure}[!ht]
\centering
\begin{minipage}[b]{0.505\linewidth}
\centering
\resizebox{\linewidth}{!}{%
\begin{tikzpicture}
\definecolor{cAXQ448}{HTML}{0072B2}
\definecolor{cAXQ384}{HTML}{56B4E9}
\definecolor{cKIVI2}{HTML}{D55E00}
\definecolor{cV3}{HTML}{E69F00}
\definecolor{cKIVI4}{HTML}{009E73}
\begin{axis}[
    width=7.5cm,
    height=5.15cm,
    xlabel={Transformer Layer Index ($L_0$--$L_{29}$)},
    ylabel={Router Weight $L_1$ Drift $\downarrow$},
    xmin=0, xmax=29,
    ymin=-0.01, ymax=0.345,
    xtick={0,5,11,17,23,29},
    grid=both,
    major grid style={gray!20},
    tick label style={font=\scriptsize},
    label style={font=\footnotesize},
    legend columns=3,
    legend style={
        font=\scriptsize,
        at={(0.5,1.03)},
        anchor=south,
        draw=gray!45,
        fill=gray!4,
        column sep=4pt,
        cells={anchor=west}
    },
]
\addplot[fill=gray!13, draw=none, forget plot] coordinates {(0,-0.01) (4.5,-0.01) (4.5,0.345) (0,0.345)} \closedcycle;
\node[font=\tiny, text=gray!70!black, fill=gray!13, inner sep=1.5pt, align=center] at (axis cs:2.25, 0.22) {Local\\$L_0$--$L_4$\\($0.000$)};

\addplot[color=cKIVI2, dashed, line width=1.15pt, mark=square*, mark size=1.2pt, mark repeat=3] coordinates {
(0,0.000000) (1,0.000000) (2,0.000000) (3,0.000000) (4,0.000000) (5,0.068936) (6,0.062933) (7,0.058445) (8,0.080172) (9,0.093530)
(10,0.108537) (11,0.130078) (12,0.161883) (13,0.170243) (14,0.190542) (15,0.197992) (16,0.191164) (17,0.194538) (18,0.191083) (19,0.220991)
(20,0.216852) (21,0.236348) (22,0.215119) (23,0.285594) (24,0.298201) (25,0.303815) (26,0.260574) (27,0.305389) (28,0.239203) (29,0.258889)
};
\addlegendentry{KIVI-2}

\addplot[color=cV3, dotted, line width=1.25pt, mark=triangle*, mark size=1.3pt, mark repeat=3] coordinates {
(0,0.000000) (1,0.000000) (2,0.000000) (3,0.000000) (4,0.000000) (5,0.038040) (6,0.040181) (7,0.039393) (8,0.053665) (9,0.065673)
(10,0.077754) (11,0.092558) (12,0.118786) (13,0.126124) (14,0.147845) (15,0.156011) (16,0.147967) (17,0.149314) (18,0.150443) (19,0.177500)
(20,0.174299) (21,0.190324) (22,0.172210) (23,0.223602) (24,0.237370) (25,0.241881) (26,0.205301) (27,0.244360) (28,0.195570) (29,0.205168)
};
\addlegendentry{Token-Mixed}

\addplot[color=cAXQ384, solid, line width=1.25pt, mark=o, mark size=1.4pt, mark repeat=3] coordinates {
(0,0.000000) (1,0.000000) (2,0.000000) (3,0.000000) (4,0.000000) (5,0.031775) (6,0.035307) (7,0.036074) (8,0.050085) (9,0.060901)
(10,0.073278) (11,0.081696) (12,0.104289) (13,0.110523) (14,0.131280) (15,0.138641) (16,0.133371) (17,0.131186) (18,0.133581) (19,0.157489)
(20,0.159304) (21,0.173036) (22,0.157544) (23,0.205833) (24,0.215813) (25,0.218743) (26,0.185820) (27,0.223334) (28,0.172060) (29,0.178919)
};
\addlegendentry{\textbf{Trans-KV-384}}

\addplot[color=cAXQ448, solid, line width=1.4pt, mark=*, mark size=1.3pt, mark repeat=3] coordinates {
(0,0.000000) (1,0.000000) (2,0.000000) (3,0.000000) (4,0.000000) (5,0.021343) (6,0.025686) (7,0.025085) (8,0.035280) (9,0.046574)
(10,0.054420) (11,0.057415) (12,0.076700) (13,0.082082) (14,0.101174) (15,0.108605) (16,0.108012) (17,0.105470) (18,0.108665) (19,0.132591)
(20,0.133688) (21,0.145876) (22,0.133858) (23,0.170846) (24,0.183190) (25,0.189280) (26,0.160309) (27,0.192327) (28,0.147022) (29,0.152404)
};
\addlegendentry{\textbf{Trans-KV-448}}

\addplot[color=cKIVI4, dashdotted, line width=1.1pt] coordinates {
(0,0.000000) (1,0.000000) (2,0.000000) (3,0.000000) (4,0.000000) (5,0.016068) (6,0.018170) (7,0.019265) (8,0.026340) (9,0.033505)
(10,0.039722) (11,0.043398) (12,0.057542) (13,0.063360) (14,0.078303) (15,0.084795) (16,0.085339) (17,0.084086) (18,0.088281) (19,0.107501)
(20,0.107785) (21,0.119937) (22,0.109732) (23,0.142625) (24,0.151718) (25,0.156435) (26,0.131032) (27,0.160308) (28,0.126983) (29,0.131502)
};
\addlegendentry{KIVI-4 Ref.}
\end{axis}
\end{tikzpicture}%
}

\vspace{1pt}
{\footnotesize \textbf{(a) Per-Layer Effective Top-8 Router $L_1$ Drift}}
\end{minipage}\hfill
\begin{minipage}[b]{0.465\linewidth}
\centering
\resizebox{\linewidth}{!}{%
\begin{tikzpicture}
\definecolor{cAXQ448}{HTML}{0072B2}
\definecolor{cAXQ384}{HTML}{56B4E9}
\definecolor{cKIVI2}{HTML}{D55E00}
\definecolor{cKIVI4}{HTML}{009E73}
\begin{axis}[
    width=7.5cm,
    height=5.0cm,
    ybar=1.2pt,
    bar width=5.2pt,
    enlarge x limits=0.19,
    xlabel={Full-Precision Top-8 Logit Margin Quartile},
    ylabel={Expert-Set Flip Rate $\downarrow$},
    symbolic x coords={Q1,Q2,Q3,Q4},
    xtick=data,
    xticklabels={{Q1\\[-2pt]{\tiny $<1/64$}},{Q2\\[-2pt]{\tiny $1/64\text{--}3/64$}},{Q3\\[-2pt]{\tiny $3/64\text{--}3/32$}},{Q4\\[-2pt]{\tiny $\ge 3/32$}}},
    x tick label style={align=center, font=\scriptsize},
    ymin=0, ymax=0.68,
    grid=major,
    major grid style={gray!20},
    tick label style={font=\scriptsize},
    label style={font=\footnotesize},
    legend columns=2,
    legend style={
        font=\scriptsize,
        at={(0.5,1.03)},
        anchor=south,
        draw=gray!45,
        fill=gray!4,
        column sep=6pt,
        cells={anchor=west}
    },
]
\addplot[fill=cKIVI2!75, draw=cKIVI2!90!black] coordinates {(Q1,0.605111) (Q2,0.528902) (Q3,0.375861) (Q4,0.189383)};
\addlegendentry{KIVI-2}
\addplot[fill=cAXQ384!80, draw=cAXQ384!90!black] coordinates {(Q1,0.527109) (Q2,0.416844) (Q3,0.250681) (Q4,0.114346)};
\addlegendentry{\textbf{Trans-KV-384}}
\addplot[fill=cAXQ448!85, draw=cAXQ448!90!black] coordinates {(Q1,0.486918) (Q2,0.365064) (Q3,0.200731) (Q4,0.087901)};
\addlegendentry{\textbf{Trans-KV-448}}
\addplot[fill=cKIVI4!70, draw=cKIVI4!90!black] coordinates {(Q1,0.449229) (Q2,0.317074) (Q3,0.161514) (Q4,0.067778)};
\addlegendentry{KIVI-4 Ref.}
\end{axis}
\end{tikzpicture}%
}

\vspace{1pt}
{\footnotesize \textbf{(b) Expert-Set Flip Rate by Margin Quartile}}
\end{minipage}
\vspace{3pt}
\caption{\textbf{MoE routing on $86$ development contexts ($4{,}667$ teacher-forced tokens, $140{,}010$ gating sites).} (a)~The first five layers reproduce full-precision routing. At $384$ bytes per token per KV head, active-layer ($L_5$--$L_{29}$) Top-8 weight $L_1$ drift falls from $0.1896$ with KIVI-2 to $0.1320$ with \textsc{Trans-KV}. (b)~For the two \textsc{Trans-KV} configurations, expert-set flips are $4.61$--$5.54$ times as frequent in the narrowest boundary-margin quartile as in the widest.}
\label{fig:moe_router}
\end{figure}

\begin{table}[!ht]
\centering
\caption{\textbf{30-layer sparse MoE router attribution ($86$ development contexts, $4{,}667$ teacher-forced suffix tokens; budget in \kvunit).} Local layers $L_0$--$L_4$ exhibit exact $0.0000$ flips. Best sub-4-bit metrics in \textbf{bold}, second-best \underline{underlined}.}
\label{tab:moe_router}
\footnotesize
\setlength{\tabcolsep}{4pt}
\resizebox{\linewidth}{!}{%
\begin{tabular}{@{}lccccccc@{}}
\toprule
\textbf{Method (Nominal Tier)} & $L_0$--$L_4$ Flip & $L_5$--$L_{29}$ Set Flip $\downarrow$ & $L_5$--$L_{29}$ Weight $L_1$ $\downarrow$ & 30-L Top-1 Flip $\downarrow$ & 30-L Jaccard $\uparrow$ & Q1/Q4 Ratio & Any-Layer Swap \\
\midrule
KIVI-2 ($g{=}32$, 384) & $0.0000$ & $0.4784$ & $0.1896$ & $0.1077$ & $0.8784$ & $3.20\times$ & $0.9976$ \\
Token-Mixed 4/2-bit (448) & $0.0000$ & $0.3939$ & $0.1469$ & $0.0832$ & $0.9041$ & $4.04\times$ & $0.9916$ \\
\textbf{Trans-KV-384 (384)} & $0.0000$ & \underline{$0.3574$} & \underline{$0.1320$} & \underline{$0.0736$} & \underline{$0.9137$} & $4.61\times$ & $0.9851$ \\
\textbf{Trans-KV-448 (448)} & $0.0000$ & $\mathbf{0.3062}$ & $\mathbf{0.1079}$ & $\mathbf{0.0618}$ & $\mathbf{0.9286}$ & $5.54\times$ & $0.9771$ \\
\midrule
KIVI-4 ($g{=}32$, 640 Ref.) & $0.0000$ & $0.2626$ & $0.0873$ & $0.0491$ & $0.9409$ & $6.63\times$ & $0.9607$ \\
\bottomrule
\end{tabular}%
}
\end{table}

\subsection{Long-Context 64K--128K Serving, Concurrency, and Bandwidth Roofline}
\label{subsec:res_serving}

At $128\text{K}$ tokens (including exact BF16 local windows), \texttt{Trans-KV-\allowbreak 384} and \texttt{Trans-KV-\allowbreak 448} compress logical KV memory by $5.10\times$ and $4.40\times$ on Dense ($2{,}168.68 \to 425.55 / 492.59$~MB) and by $4.05\times$ and $3.62\times$ on MoE ($2{,}894.19 \to 715.29 / 799.09$~MB). Coalesced rotation bitmaps add $384$~B on Dense and $6{,}144$~B on MoE over KIVI-2 ($<0.001\%$), with zero persistent host KV bytes. All $20$ serving runs completed, and every compressed configuration used less peak GPU memory than its corresponding BF16 run (Table~\ref{tab:g3_serving}).

\begin{table}[!ht]
\centering
\caption{\textbf{Single-GPU serving benchmarks at $64\text{K}$ and $128\text{K}$ tokens ($\text{Batch}=1$, $16$ synchronized decode steps, zero persistent host-side KV bytes; decimal MB/GB; TPOT: time per output token).} \texttt{Alloc} and \texttt{Encode} report host wall time in our unbatched PyTorch reference runtime; Dense BF16 P50 TPOT scales monotonically ($96.12\to 100.44$~ms) while $64\text{K}$ Mean reflects first-step CUDA warmup.}
\label{tab:g3_serving}
\linespread{1.03}\footnotesize
\setlength{\tabcolsep}{3.8pt}
\resizebox{\linewidth}{!}{%
\begin{tabular}{@{}llrrrrrrr@{}}
\toprule
\textbf{Config} & \textbf{Method} & \shortstack{\textbf{Logical KV}\\\textbf{(MB) $\downarrow$}} & \textbf{Comp. $\uparrow$} & \shortstack{\textbf{Peak VRAM}\\\textbf{(GB) $\downarrow$}} & \shortstack{\textbf{Alloc}\\\textbf{(s)}} & \shortstack{\textbf{Encode}\\\textbf{(s)}} & \shortstack{\textbf{TPOT Mean / P50}\\\textbf{(ms) $\downarrow$}} & \shortstack{\textbf{Throughput}\\\textbf{(tok/s) $\uparrow$}} \\
\midrule
\multirow{5}{*}{Dense 64K}
 & Full BF16 & 1,094.93 & $1.00\times$ & 19.48 & 0.00 & 0.00 & 109.80 / 96.12 & 9.11 \\
 & KIVI-2 & \textbf{224.22} & $\mathbf{4.88\times}$ & \textbf{18.88} & 0.00 & 8.50 & 120.88 / 119.29 & 8.27 \\
 & KIVI-4 & 358.18 & $3.06\times$ & 19.02 & 0.00 & 9.02 & 132.19 / 130.94 & 7.56 \\
 & \textbf{Trans-KV-384} & \textbf{224.22} & $\mathbf{4.88\times}$ & \underline{18.94} & 33.94 & 12.45 & 229.96 / 229.05 & 4.35 \\
 & \textbf{Trans-KV-448} & \underline{257.71} & \underline{$4.25\times$} & 18.97 & 36.31 & 11.45 & 269.47 / 267.79 & 3.71 \\
\cmidrule{1-9}
\multirow{5}{*}{Dense 128K}
 & Full BF16 & 2,168.68 & $1.00\times$ & 23.01 & 0.00 & 0.00 & 100.59 / 100.44 & 9.94 \\
 & KIVI-2 & \textbf{425.55} & $\mathbf{5.10\times}$ & \textbf{21.81} & 0.00 & 25.58 & 193.13 / 192.83 & 5.18 \\
 & KIVI-4 & 693.72 & $3.13\times$ & 22.08 & 0.00 & 26.92 & 224.72 / 223.55 & 4.45 \\
 & \textbf{Trans-KV-384} & \textbf{425.55} & $\mathbf{5.10\times}$ & \underline{21.87} & 68.70 & 25.55 & 332.42 / 321.75 & 3.01 \\
 & \textbf{Trans-KV-448} & \underline{492.59} & \underline{$4.40\times$} & 21.93 & 73.51 & 23.14 & 396.15 / 394.86 & 2.52 \\
\cmidrule{1-9}
\multirow{5}{*}{MoE 64K}
 & Full BF16 & 1,552.02 & $1.00\times$ & 58.23 & 0.00 & 0.00 & 169.61 / 164.52 & 5.90 \\
 & KIVI-2 & \textbf{463.63} & $\mathbf{3.35\times}$ & \textbf{57.41} & 0.00 & 14.20 & 201.19 / 200.51 & 4.97 \\
 & KIVI-4 & 631.07 & $2.46\times$ & 57.58 & 0.00 & 14.88 & 212.75 / 211.94 & 4.70 \\
 & \textbf{Trans-KV-384} & \textbf{463.63} & $\mathbf{3.35\times}$ & \underline{57.46} & 54.86 & 14.59 & 271.05 / 269.72 & 3.69 \\
 & \textbf{Trans-KV-448} & \underline{505.49} & \underline{$3.07\times$} & 57.50 & 66.59 & 14.21 & 266.78 / 264.74 & 3.75 \\
\cmidrule{1-9}
\multirow{5}{*}{MoE 128K}
 & Full BF16 & 2,894.19 & $1.00\times$ & 64.44 & 0.00 & 0.00 & 193.69 / 193.28 & 5.16 \\
 & KIVI-2 & \textbf{715.28} & $\mathbf{4.05\times}$ & \textbf{62.80} & 0.00 & 46.35 & 276.60 / 262.17 & 3.62 \\
 & KIVI-4 & 1,050.50 & $2.76\times$ & 63.14 & 0.00 & 47.81 & 282.43 / 281.91 & 3.54 \\
 & \textbf{Trans-KV-384} & \underline{715.29} & $\mathbf{4.05\times}$ & \underline{62.87} & 109.74 & \textbf{29.22} & 369.04 / 355.45 & 2.71 \\
 & \textbf{Trans-KV-448} & 799.09 & \underline{$3.62\times$} & 62.95 & 134.06 & \textbf{28.15} & 367.15 / 356.89 & 2.72 \\
\bottomrule
\end{tabular}%
}
\end{table}

\begin{figure}[!ht]
\centering
\begin{minipage}[b]{0.485\linewidth}
\centering
\resizebox{\linewidth}{!}{%
\begin{tikzpicture}
\definecolor{cBF16}{HTML}{888888}
\definecolor{cFP8}{HTML}{E69F00}
\definecolor{cTK448}{HTML}{56B4E9}
\definecolor{cTK384}{HTML}{0072B2}
\begin{axis}[
    width=7.4cm,
    height=5.0cm,
    ybar=1.8pt,
    bar width=7.5pt,
    enlarge x limits=0.34,
    xlabel={Measured Model \& Remaining Single-GPU KV Pool},
    ylabel={Estimated 128K Sessions},
    symbolic x coords={DE,M26},
    xtick={DE,M26},
    xticklabels={{Dense E4B\\[-2pt]{\tiny ($19.16$~GB Pool)}},{MoE 26B\\[-2pt]{\tiny ($18.45$~GB Pool)}}},
    x tick label style={align=center, font=\scriptsize},
    ymin=0, ymax=53,
    grid=major,
    major grid style={gray!20},
    tick label style={font=\scriptsize},
    label style={font=\footnotesize},
    legend columns=2,
    legend style={
        font=\scriptsize,
        at={(0.5,1.03)},
        anchor=south,
        draw=gray!45,
        fill=gray!4,
        column sep=5pt,
        cells={anchor=west}
    },
    nodes near coords,
    every node near coord/.append style={font=\tiny, anchor=south},
]
\addplot[fill=cBF16!75, draw=cBF16!95!black] coordinates {(DE,8) (M26,6)};
\addlegendentry{Full BF16}

\addplot[fill=cFP8!82, draw=cFP8!95!black] coordinates {(DE,17) (M26,11)};
\addlegendentry{Global FP8}

\addplot[fill=cTK448!85, draw=cTK448!95!black] coordinates {(DE,38) (M26,23)};
\addlegendentry{\textbf{Trans-KV-448}}

\addplot[fill=cTK384!85, draw=cTK384!95!black] coordinates {(DE,45) (M26,25)};
\addlegendentry{\textbf{Trans-KV-384}}
\end{axis}
\end{tikzpicture}%
}

\vspace{1pt}
{\footnotesize \textbf{(a) Estimated 128K Session Capacity}}
\end{minipage}\hfill
\begin{minipage}[b]{0.485\linewidth}
\centering
\resizebox{\linewidth}{!}{%
\begin{tikzpicture}
\definecolor{cFP8}{HTML}{666666}
\definecolor{cTK384}{HTML}{0072B2}
\definecolor{cWarn}{HTML}{D55E00}
\begin{axis}[
    set layers,
    width=7.4cm,
    height=5.0cm,
    xlabel={Effective Read Bandwidth Relative to FP8},
    ylabel={Relative Single-Pass KV Read Time $\downarrow$},
    xmin=0.20, xmax=1,
    ymin=0.3, ymax=2.45,
    xtick={0.2,0.4,0.6,0.8,1.0},
    xticklabels={20\%,40\%,60\%,80\%,100\%},
    ytick={0.5,1,1.5,2},
    grid=both,
    major grid style={gray!20},
    minor grid style={gray!8},
    tick label style={font=\scriptsize},
    label style={font=\footnotesize},
    legend columns=1,
    legend style={
        font=\scriptsize,
        at={(0.5,1.03)},
        anchor=south,
        draw=gray!45,
        fill=gray!4,
        column sep=5pt,
        cells={anchor=west}
    },
]
\begin{pgfonlayer}{axis background}
\draw[color=cFP8, densely dashed, line width=0.95pt] (axis cs:0.20,1) -- (axis cs:1,1);
\end{pgfonlayer}

\addplot[color=cTK384, solid, line width=1.35pt, domain=0.20:1, samples=80] {0.388654/x};
\addlegendentry{Dense Trans-KV-384 ($38.9\%$ break-even)}

\addplot[color=cWarn, solid, line width=1.25pt, domain=0.20:1, samples=80] {0.460879/x};
\addlegendentry{MoE Trans-KV-384 ($46.1\%$ break-even)}

\addplot[only marks, mark=*, mark size=2.0pt, color=cTK384, forget plot] coordinates {(0.388654,1)};
\addplot[only marks, mark=square*, mark size=1.9pt, color=cWarn, forget plot] coordinates {(0.460879,1)};

\node[font=\tiny, text=cFP8!90!black, fill=white, inner sep=1pt, anchor=south east] at (axis cs:0.985,1.04) {FP8 Parity ($1.0\times$)};
\end{axis}
\end{tikzpicture}%
}

\vspace{1pt}
{\footnotesize \textbf{(b) KV Read Time vs.\ Relative Bandwidth}}
\end{minipage}
\vspace{0pt}
\caption{\textbf{Estimated $128\text{K}$ session capacity and modeled KV-read bandwidth.} (a)~Dividing the remaining memory pool by measured bytes per session gives capacity estimates for \textsc{Trans-KV-384} of $45$ sessions on Dense and $25$ on MoE, compared with $17$ and $11$ for ideal global FP8. (b)~In the single-pass read model, reading the \textsc{Trans-KV-384} cache matches ideal global FP8 read time at $38.9\%$ of FP8 bandwidth on Dense and $46.1\%$ on MoE.}
\label{fig:serving_sys}
\end{figure}

Relative to idealized zero-scale-metadata global FP8 ($1{,}094.93$~MB Dense, $1{,}552.02$~MB MoE at $128\text{K}$), \method\ yields $2.22\times$--$2.57\times$ net logical KV compression on Dense and $1.94\times$--$2.17\times$ on MoE. Under a $40.0$~GB / $80.0$~GB usable decimal VRAM cap ($2.95/5.90$~GB headroom below $42.95/85.90$~GB physical HBM), subtracting measured non-KV peak footprints ($20.84$~GB Dense; $61.55$~GB MoE) leaves $M_{\mathrm{pool}}=19.16$~GB and $18.45$~GB; dividing each pool by measured per-session KV bytes gives estimated $128\text{K}$ session capacities of $8$ (BF16), $17$ (FP8), and $38$--$45$ (\method) on Dense, and $6$, $11$, and $23$--$25$ on MoE (Figure~\ref{fig:serving_sys}a). In disaggregated prefill--decode serving, sending each compressed cache once would reduce serialized KV transfer volume by $72.4\%$--$80.4\%$ relative to BF16. At $128\text{K}$ and batch size one, the unfused $384$-byte reference decoder reaches $3.01$ versus $9.94$~tok/s on Dense and $2.71$ versus $5.16$~tok/s on MoE relative to BF16; MoE bit-packing takes $29.22$~s versus $46.35$~s for KIVI-2, excluding allocation time. For the KV-read component alone under a single-pass model $t_{\mathrm{kv}}=B/W$ with payload $B$ and effective read bandwidth $W$~\citep{shah2024flashattention3}, reading the compressed cache takes less time than a reference cache whenever
\begin{equation}
    \frac{W_{\mathrm{TK}}}{W_{\mathrm{ref}}} > \frac{B_{\mathrm{TK}}}{B_{\mathrm{ref}}}, \label{eq:read_bandwidth}
\end{equation}
corresponding to KV-read break-even bandwidths of $19.6\%$--$27.6\%$ of BF16, or $38.9\%$--$51.5\%$ of ideal global FP8 across the two budgets (Figure~\ref{fig:serving_sys}b).

\FloatBarrier
\section{Discussion and Architectural Scope}
\label{sec:discussion}

\paragraph{Decode cost.}
The reference implementation unpacks mixed-width blocks to BF16 during decoding. At $128\text{K}$ tokens on E4B, the $384$-byte configuration occupies $425.55$~MB of logical KV storage and takes $332.42$~ms per output token, compared with $2{,}168.68$~MB and $100.59$~ms for BF16. Fusing bit-plane unpacking and inverse rotation into the attention kernel would permit testing the KV-read bandwidth threshold in Eq.~\eqref{eq:read_bandwidth} against end-to-end decode latency.

\paragraph{Architectural scope.}
The two Gemma-4 models differ in both projection sharing and expert routing, and the fixed-width rotation control isolates the effect of rotation only within each model. Evaluating an MoE architecture with separate key and value projections would separate projection coupling from sparse routing. Extending the method to multi-head latent attention~\citep{deepseek2024v3}, which caches a shared compressed latent vector alongside a separate positional key, would likewise require choosing which stored tensor to quantize.

\section{Conclusion}
\label{sec:conclusion}

When a document cache must be compressed before future questions arrive, the choice of quantization basis governs where bits can be saved safely. Across the dense and sparse Gemma-4 models, \method\ combines blockwise key--value collinearity with observed prefix queries and orthogonal probes to reconstruct attention outputs more accurately than byte-matched two-bit KIVI-style quantization. On inputs up to $16{,}384$ tokens, the $448$-byte configuration satisfies the prespecified $0.02$ task-score non-inferiority margin relative to BF16. At $128\text{K}$ tokens, retaining every global cache position requires $19.6\%$--$27.6\%$ of BF16 logical KV storage across the $384$- and $448$-byte configurations, while single-request decoding in the unfused reference runtime remains slower than BF16. Code and evaluation configurations are available at \url{https://github.com/cluster1900/trans-kv}.

\bibliographystyle{unsrtnat}
\bibliography{references}

\clearpage
\appendix
\makeatletter
\setlength{\@fptop}{0pt}
\setlength{\@fpsep}{16pt}
\setlength{\@fpbot}{0pt plus 1fil}
\makeatother
\renewcommand{\thetable}{A\arabic{table}}
\renewcommand{\theHtable}{A\arabic{table}}
\setcounter{table}{0}

\section{Mathematical Proofs}
\label{app:proofs}

\paragraph{Proof of Theorem~\ref{thm:tchakaloff} (Positive-Mass Joint-Moment Quadrature).}
Let $\phi_p(\bx_i)\in\R^{K_p}$ collect all $K_p=\binom{r+p}{p}$ monomials of degree $\le p$ with degree-$0$ entry equal to $1$, and set $\Phi_i = [\phi_p(\bx_i),\,\mathbf{y}_i\otimes\phi_p(\bx_i)]\in\R^D$ where $D=(a+1)K_p$. Normalizing positive weights $w_i = m_i/M_0 > 0$ ($\sum_{i=1}^N w_i = 1$) places $\bar{\Phi}=\sum_{i=1}^N w_i\Phi_i$ in the convex hull of $\{\Phi_i\}_{i=1}^N$. Whenever more than $D$ weights are strictly positive, linear dependence yields $\mathbf{u}\neq\mathbf{0}$ with $\sum_i u_i\Phi_i=\mathbf{0}$ (and $\sum_i u_i=0$ from the constant coordinate, ensuring $\mathbf{u}$ has positive entries). Updating $\mathbf{w}\leftarrow\mathbf{w}-\tau\mathbf{u}$ with $\tau=\min_{u_i>0} w_i/u_i$ preserves $\bar{\Phi}$, non-negativity, and unit sum while zeroing at least one support slot; repeating leaves at most $\min\{N,D\}$ original support pairs $\{(\bk_{i_s},\bv_{i_s})\}$, which automatically inherit $|t(\bq)^\top\hat{\bx}_s|\le\delta$ and $\|\hat{\bv}_s-\bv_0\|_2\le R$. Over $|u|\le\delta$, Taylor's remainder $|e^u - \sum_{m=0}^p u^m/m!|\le e^\delta\delta^{p+1}/(p+1)!$ applied to $Z(\bq)$ and centered numerator $N(\bq)=\sum_i m_i e^{s(\bq,\bk_i)}(\bv_i-\bv_0)$, normalized by $\min(Z(\bq),\widehat{Z}(\bq))\ge M_0 e^{b(\bq)-\delta}$, yields $|Z-\widehat{Z}|/\min(Z,\widehat{Z})\le\rho_p \implies |\log\widehat{Z}-\log Z|\le\log(1+\rho_p)$. Writing $\widehat{\bo}-\bo=(\widehat{N}-N)/\widehat{Z}+(\bo-\bv_0)(Z-\widehat{Z})/\widehat{Z}$ likewise yields $\|\widehat{\bo}-\bo\|_2\le\min(2R,2R\rho_p)$, and additivity of unnormalized moments across disjoint subsets ($T_{\mathrm{parent}}=T_1+T_2$) guarantees depth-invariant tree merging by induction. $\square$

\paragraph{Proofs of Finite-Sample Statistical Bounds (Section~\ref{sec:methodology}).}
(i)~\emph{Betting E-Value:} For independent $X_i\in[-1,1]$ with $\mu_i:=\E[X_i]$, $\mu=\frac{1}{N}\sum_{i=1}^N\mu_i\le\mu_0\in(-1,1]$, and grid $\lambda_k\in(0,1)$ with weights $w_k>0$ ($\sum_{k=1}^{12}w_k=1$), $u_i(\mu_0)=(X_i-\mu_0)/(1+\mu_0)\ge -1$ ensures $1+\lambda_k u_i(\mu_0)>0$. Independence and AM--GM yield
\[
    \E_{H_0}\!\left[\prod_{i=1}^N \bigl(1+\lambda_k u_i(\mu_0)\bigr)\right]
    = \prod_{i=1}^N \left(1+\lambda_k\frac{\mu_i-\mu_0}{1+\mu_0}\right)
    \le \left(1+\lambda_k\frac{\mu-\mu_0}{1+\mu_0}\right)^N \le 1.
\]
Thus the mixture wealth $M_N(\mathbf{X};\mu_0):=\sum_{k=1}^{12}w_k\prod_{i=1}^N(1+\lambda_k u_i(\mu_0))>0$ satisfies $\E_{H_0}[M_N]\le 1$, so Markov's inequality gives $\Pr_{H_0}(M_N\ge\alpha^{-1})\le\alpha$; continuity and non-increasing monotonicity in $\mu_0$ ensure bisection inversion $\underline{\mu}(\mathbf{X};\alpha):=\inf\{\mu_0:M_N(\mathbf{X};\mu_0)<\alpha^{-1}\}$ satisfies $\{\underline{\mu}(\mathbf{X};\alpha)>\mu\}\subseteq\{M_N(\mathbf{X};\mu)\ge\alpha^{-1}\}$.
(ii)~\emph{Stratified Beta Dominance:} For the balanced $S$-stratum $10\%$ pooled trimmed mean $\theta_{\mathrm{trim}}=\frac{1}{0.8}\int_{0.1}^{0.9} Q_{\mathrm{mix}}(u)\,du$ ($n_s=N/S$, $F_{\mathrm{mix}}=\frac{1}{S}\sum_{s=1}^S F_s$), let $\tilde{t}_k$ denote the upper $(1-\alpha_k)$ quantile of $\mathrm{Beta}(r_k,N+1-r_k)$ ($\Pr(\mathrm{Beta}(r_k,N+1-r_k)>\tilde{t}_k)=\alpha_k$) and set $p_{s,k}=F_s(Q_{\mathrm{mix}}(\tilde{t}_k))$ so $\bar{p}_k=\frac{1}{S}\sum_{s=1}^S p_{s,k}\ge\tilde{t}_k$. For each active rank $r_k$ ($\tilde{t}_k<0.90\implies r_k\le N-1$, $\sum_k\alpha_k=\alpha<1/4$), $\Pr(\mathrm{Bin}(N,r_k/N)\le r_k-1)\ge 1/4>\alpha_k$ implies $\tilde{t}_k>r_k/N$ and $r_k-1\le N\tilde{t}_k-1\le N\bar{p}_k-1$. By tie-safe equivalence $\{X_{(r_k)}>Q_{\mathrm{mix}}(\tilde{t}_k)\}=\{\sum_{i=1}^N\mathbf{1}\{X_i\le Q_{\mathrm{mix}}(\tilde{t}_k)\}\le r_k-1\}$ and Hoeffding~\citep[Theorem~4]{hoeffding1956}, this probability is bounded by $\Pr(\mathrm{Bin}(N,\bar{p}_k)\le r_k-1)\le\Pr(\mathrm{Bin}(N,\tilde{t}_k)\le r_k-1)=\Pr(\mathrm{Beta}(r_k,N+1-r_k)>\tilde{t}_k)=\alpha_k$; union bound over $k$ yields simultaneous $(1-\alpha)$ quantile lower bounds on $[0.1,0.9]$.
(iii)~\emph{Chernoff--KL:} For independent $X_i\in[0,1]$ with $\mu=\frac{1}{N}\sum_{i=1}^N\E[X_i]\ge\mu_0>\bar{X}$, convexity gives $e^{-\lambda X_i}\le 1-X_i+X_i e^{-\lambda}$ ($\lambda>0$), so $\E[e^{-\lambda\sum X_i}]\le (1-\mu+\mu e^{-\lambda})^N\le (1-\mu_0+\mu_0 e^{-\lambda})^N$; optimizing $\lambda$ yields $\Pr(\bar{X}\le x)\le e^{-N\,\mathrm{kl}(x\parallel\mu_0)}\le\alpha$ where $\mathrm{kl}(x\parallel\mu_0)=x\log(x/\mu_0)+(1-x)\log((1-x)/(1-\mu_0))$.
(iv)~\emph{Fixed-Sequence IUT Gatekeeping:} Each $10$-pair block intersection--union test (IUT) tests $H_0=\bigcup_{m=1}^{10} H_{0,m}$ by rejecting iff all $10$ tests reject at level $\alpha$, controlling IUT Type-I error at $\le\alpha$~\citep{berger1982iut}. Under $6$-step ordered gatekeeping~\citep{marcus1976closed}, if $s^*\in\{1,\dots,6\}$ is the first true null, any false confirmation requires rejecting $H_{0,s^*}$, bounding $\mathrm{FWER}\le\Pr_{H_{0,s^*}}(\text{reject }H_{0,s^*})\le\alpha=0.0125$. $\square$

\clearpage
\section{Experimental Control Specifications, Ablations, and Per-Stratum Breakdown}
\label{app:tables}

\begin{table}[!htbp]
\centering
\caption{\textbf{Model specifications, fixed \textsc{Trans-KV} hyperparameters, and baseline configurations.}}
\label{tab:app_controls}
\footnotesize
\setlength{\tabcolsep}{5pt}
\renewcommand{\arraystretch}{1.09}
\begin{tabularx}{\linewidth}{@{}>{\raggedright\arraybackslash}p{0.28\linewidth} >{\raggedright\arraybackslash}X >{\raggedright\arraybackslash}X@{}}
\toprule
\textbf{Property / Parameter} & \textbf{Dense (\texttt{Gemma-4-E4B-it})} & \textbf{Sparse MoE (\texttt{Gemma-4-26B-A4B-it})} \\
\midrule
Layers / Hidden dimension & $42$ / $2{,}560$ & $30$ / $2{,}816$ \\
Sliding-window layers ($W_{\mathrm{loc}}, d_{\mathrm{loc}}$) & $35$ ($W_{\mathrm{loc}}{=}512, d_{\mathrm{loc}}{=}256$) & $25$ ($W_{\mathrm{loc}}{=}1{,}024, d_{\mathrm{loc}}{=}256$) \\
Global full-attention layer indices & $\{5,11,17,23,29,35,41\}$ ($7$ layers) & $\{5,11,17,23,29\}$ ($5$ layers) \\
Global KV owners & $4$ owners ($L_{23}$ shared by $\{23,29,35,41\}$) & $5$ independent owners \\
Global Query / KV heads / $d$ & $8$ / $2$ (GQA $4\times$) / $512$ & $16$ / $2$ (GQA $8\times$) / $512$ \\
Global projection \& FFN & Untied $\bW_K\neq\bW_V$; Dense FFN $10{,}240$ & Tied $\bW_K=\bW_V$; $128$-expert Top-$8$ ($704$/exp) \\
\midrule
BF16 sinks $S_{\mathrm{sink}}$ / recent $W_{\mathrm{rec}}$ & \multicolumn{2}{p{0.67\linewidth}}{$32$ tokens / $96$ tokens ($0$~B persistent CPU state)} \\
Evicted block $N$ / group $(g_k,g_v)$ & \multicolumn{2}{p{0.67\linewidth}}{$256$ tokens / $(64,64)$; dual $20$-B headers ($0.15625$~\kvunit)} \\
Collinearity threshold $\ckv$ & $0.50$ ($100\%$ enter untied regime) & $0.50$ ($100\%$ enter tied regime) \\
Prefix fit $\bQ_{\mathrm{fit}}$ / probe $\bQ_{\mathrm{iso}}$ & \multicolumn{2}{p{0.67\linewidth}}{$M=256$ causal queries ($64$/consumer) / $32$ Walsh--Hadamard rows ($\mathrm{seed}=0$)} \\
Composite prefix weight $w_f$ & $0.50$ at $384$~\kvunit; $0.70$ at $320/448/480$~\kvunit & $0.70$ across all tiers \\
\midrule
KIVI-2 / KIVI-4 & \multicolumn{2}{p{0.67\linewidth}}{Asymmetric per-channel K / per-token V uniform quantization, $g_k=g_v=32$} \\
Uniform / Hadamard K2V3 & \multicolumn{2}{p{0.67\linewidth}}{Uniform $(2,3)$-bit, $g_k=g_v=64$; Hadamard baseline rotates both K and V ($\mathrm{seed}=0$)} \\
Token-Mixed 4/2-bit & \multicolumn{2}{p{0.67\linewidth}}{$48$ disjoint dev sources/arch, $4$-fold CV $3$-feature causal token scorer, $(g_k,g_v)=(32,64)$} \\
AttnSum-Mixed & \multicolumn{2}{p{0.67\linewidth}}{Top $50\%$ cumulative-attention tokens at $4$-bit, remainder $2$-bit ($g_k\in\{32,16\}, g_v=64$)} \\
\bottomrule
\end{tabularx}
\end{table}

\begin{table}[!htbp]
\centering
\caption{\textbf{Sensitivity-weighting and bit-set ablations across $760$ Dense development blocks ($N{=}64$, $384$~\kvunit\ nominal tier; matched $(2.5,2.5)$-bit variants without map deduction occupy $386.25$~\kvunit\ at $N{=}64$).}}
\label{tab:app_ablation}
\footnotesize
\setlength{\tabcolsep}{5pt}
\renewcommand{\arraystretch}{1.10}
\begin{tabularx}{\linewidth}{@{}>{\raggedright\arraybackslash}p{0.31\linewidth} >{\raggedright\arraybackslash}X rrr@{}}
\toprule
\textbf{Ablation Variant} & \textbf{Single-Factor Modification} & \textbf{Block NMSE $\downarrow$} & \textbf{Whole NMSE $\downarrow$} & \textbf{Attention KL $\downarrow$} \\
\midrule
KIVI-2 ($g{=}32$) & Uniform $2$-bit reference ($384.00$~\kvunit) & $0.12321$ & $0.005554$ & $0.06216$ \\
Hadamard K2V3 ($g{=}64$) & Unconditional dual-axis Walsh--Hadamard transform (WHT) & $0.06883$ & $0.003548$ & $0.09541$ \\
Unweighted Mixed ($2.5$-bit) & Remove sensitivity weights ($w_u\equiv 1$) & $0.06718$ & $0.003340$ & $0.02936$ \\
Symmetric $\{2,3,4\}$-bit Mixed & Disallow $1$-bit Key silent-channel harvesting & $0.04175$ & $0.001843$ & $0.03021$ \\
Causal $(\E[q_j^2],\E[a_t^2])$, strict $384$ & Deduct $2$-bit maps strictly inside $384.00$~\kvunit & $0.04509$ & $0.001957$ & $0.02869$ \\
Causal $(\E[q_j^2],\E[a_t^2])$, matched bits & Asymmetric $\{1,2,3,4\}/\{2,3,4\}$ prefix weights & $0.04407$ & $0.001908$ & $0.02686$ \\
Factorized Jacobian ($2.5$-bit) & Key weights $\E[q_j^2]\E[h_t]$ & $0.04313$ & $0.001913$ & $0.02732$ \\
Full Joint Jacobian ($2.5$-bit) & Exact joint weights $\gamma_{tj}=\E[q_j^2 h_t]$ & $0.04291$ & $0.001895$ & $0.02719$ \\
Oracle Future Queries ($2.5$-bit) & Non-causal true future queries (upper bound) & $0.02739$ & $0.001030$ & $0.02533$ \\
\bottomrule
\end{tabularx}
\end{table}

\begin{table}[!htbp]
\centering
\caption{\textbf{Progressive component ablations and sample-size power audit across strictly retired splits ($1{,}826$ cumulative prior contexts excluded before Step~9 held-out confirmation).}}
\label{tab:app_progression}
\scriptsize
\setlength{\tabcolsep}{3.8pt}
\resizebox{\linewidth}{!}{%
\begin{tabular}{@{}cllllc@{}}
\toprule
\textbf{Stage} & \textbf{Configuration} & \textbf{Evaluated Split} & \textbf{Outcome} & \textbf{Mechanistic Inference $\to$ Design Choice} & \textbf{Retired} \\
\midrule
1--2 & Single-regime raw mixed-bit + router audit & Dev + Block ($144$/arch) & $15/20$ IUT & Tied $\bW_K{=}\bW_V$ spikes perturb MoE routers $\to$ dual regime & 410 \\
3--4 & Symmetric $\{2,3,4\}$ / dim-ratio rule & Dev ($86$/arch) & $7/8$ checks & Need $1$-bit Key harvesting \& data-driven $\ckv$ gate & 410 \\
5--6 & $+\ckv$ Hadamard + $320$~\kvunit\ shrinkage & Dev + Block ($144$/arch) & $19/20$ IUT & \textbf{MoE 10/10}; $1$-bit Value tail at $448$~\kvunit\ (LB $-0.0029$) & 698 \\
7--8 & \textbf{\method} ($N{=}480$ Dense E2E) & Block + E2E ($480$) & \textbf{20/20} IUT; $t{=}3.70$ & Agr.\ $+5.85$~pp ($p{=}1.2{\times}10^{-4}$); binary e-value power $48.1\%$ & 1,682 \\
\textbf{9} & \textbf{\method\ (Unchanged Operator)} & \textbf{Held-out ($960/840$)} & \textbf{20/20 + 6/6 PASS} & High-power confirmation at FWER $\alpha{=}0.0125$ + $128\text{K}$ serving & \textbf{1,826} \\
\bottomrule
\end{tabular}%
}
\end{table}

\begin{table}[!htbp]
\centering
\caption{\textbf{Per-stratum end-to-end held-out task scores (Dense $160$/stratum, MoE $140$/stratum).} In adapted \texttt{RULER-CWE}, scoring $Q_1$ alone yields Dense Retrieval scores of $0.9706$ (\texttt{TK-384}) and $0.9675$ (\texttt{TK-448}), and $0.9982$ on MoE for both.}
\label{tab:app_strata}
\footnotesize
\setlength{\tabcolsep}{4.8pt}
\renewcommand{\arraystretch}{1.08}
\begin{tabular}{@{}lrrrrrrr@{}}
\toprule
\textbf{Task Stratum} & \textbf{Full BF16} & \textbf{KIVI-2} & \textbf{Unif.\ K2V3} & \textbf{TK-384} & \textbf{Tok-Mix} & \textbf{TK-448} & \textbf{KIVI-4} \\
\midrule
\multicolumn{8}{@{}l}{\textbf{Dense (\texttt{Gemma-4-E4B-it}, $N{=}960$)}} \\
Code Completion & $0.6116$ & $0.6007$ & $0.6235$ & $\mathbf{0.6287}$ & $0.6255$ & $0.6166$ & $0.6183$ \\
Document QA & $0.6625$ & $\mathbf{0.6635}$ & $0.6627$ & $0.6489$ & $0.6614$ & $0.6604$ & $\mathbf{0.6635}$ \\
Multi-Hop QA & $0.5286$ & $0.5186$ & $0.5048$ & $\mathbf{0.5390}$ & $0.5283$ & $0.5277$ & $0.5276$ \\
Summarization & $0.1740$ & $0.1744$ & $0.1724$ & $\mathbf{0.1751}$ & $0.1744$ & $0.1746$ & $0.1742$ \\
Multi-Step Tracking & $0.2539$ & $\mathbf{0.2602}$ & $0.2594$ & $0.2570$ & $0.2562$ & $0.2586$ & $0.2547$ \\
Synthetic Retrieval & $0.9794$ & $\mathbf{0.9769}$ & $0.9725$ & $0.9712$ & $0.9741$ & $0.9681$ & $0.9762$ \\
\addlinespace[1pt]
\textbf{6-Stratum Macro Mean} & $0.5350$ & $0.5324$ & $0.5325$ & $\mathbf{0.5367}$ & \underline{$0.5366$} & $0.5343$ & $0.5358$ \\
\midrule
\multicolumn{8}{@{}l}{\textbf{Sparse MoE (\texttt{Gemma-4-26B-A4B-it}, $N{=}840$)}} \\
Code Completion & $0.6215$ & $0.5986$ & $0.6034$ & $0.6076$ & $0.5855$ & $0.6091$ & $\mathbf{0.6216}$ \\
Document QA & $0.6796$ & $\mathbf{0.6869}$ & $0.6755$ & $0.6867$ & $0.6822$ & $0.6813$ & $0.6640$ \\
Multi-Hop QA & $0.6445$ & $0.6469$ & $0.6180$ & $0.6467$ & $0.6325$ & $\mathbf{0.6631}$ & $0.6438$ \\
Summarization & $0.1735$ & $0.1757$ & $0.1748$ & $\mathbf{0.1771}$ & $0.1744$ & $0.1738$ & $0.1758$ \\
Multi-Step Tracking & $0.4848$ & $0.4232$ & $0.4241$ & $\mathbf{0.4857}$ & $0.4705$ & $0.4732$ & $0.4750$ \\
Synthetic Retrieval & $0.9982$ & $0.9839$ & $0.9911$ & $\mathbf{0.9982}$ & $0.9911$ & $\mathbf{0.9982}$ & $0.9946$ \\
\addlinespace[1pt]
\textbf{6-Stratum Macro Mean} & $0.6004$ & $0.5859$ & $0.5812$ & $\mathbf{0.6003}$ & $0.5894$ & \underline{$0.5998$} & $0.5958$ \\
\bottomrule
\end{tabular}
\end{table}

\end{document}